\documentclass[10pt,twocolumn,letterpaper]{article}
\usepackage[T1]{fontenc}
\usepackage[pagenumbers]{cvpr}

\usepackage[protrusion=true,expansion=false]{microtype}

\usepackage{colortbl}
\usepackage{placeins} 

\newsavebox{\balancedtablebox}
\newcommand{\balancedtable}[3]{%
  \begingroup
  \sbox{\balancedtablebox}{\begin{tabular}{@{}#2@{}}#3\end{tabular}}%
  \dimen0=\dimexpr\textwidth-\wd\balancedtablebox\relax
  \divide\dimen0 by #1\relax
  \advance\tabcolsep by \dimen0
  \begin{tabular}{@{}#2@{}}#3\end{tabular}%
  \endgroup
}

\AtBeginDocument{\raggedbottom}

\definecolor{cvprblue}{rgb}{0.21,0.49,0.74}
\usepackage[breaklinks,colorlinks,allcolors=cvprblue,hypertexnames=false]{hyperref}
\usepackage{tabularx}

\title{AffineUp: Rethinking Feature Upsampling\\through Supervision and Representation}
\newcommand{\authorprofile}[3]{%
  \href{https://openreview.net/profile?id=\string~#2}{\textcolor{black}{#1}}%
  \textsuperscript{#3}}
\newcommand{\arxivaffiliation}[2]{\textsuperscript{#1}#2}
\author{%
  \authorprofile{Yiming Ma}{Yiming_Ma1}{1}\quad
  \authorprofile{Lixu Wang}{Lixu_Wang1}{7}\quad
  \authorprofile{Jianzhi Teng}{Jianzhi_Teng1}{2}\quad
  \authorprofile{Xiongwei Zhao}{Xiongwei_Zhao1}{3}\quad
  \authorprofile{Peng Gao}{Peng_Gao2}{4}\\[4pt]
  \authorprofile{Xinjie Li}{Xinjie_Li1}{5}\quad
  \authorprofile{Yudie Liu}{liu_yudie2}{6}\quad
  \authorprofile{Lionel Z. Wang}{Lionel_Z._WANG1}{2,*}\quad
  \authorprofile{Bin Chen}{BIN_CHEN23}{1,3,8,9,*}\\[9pt]
  \small\arxivaffiliation{1}{Chongqing Research Institute of HIT}\quad
  \small\arxivaffiliation{2}{The Hong Kong Polytechnic University}\\[2pt]
  \small\arxivaffiliation{3}{Harbin Institute of Technology, Shenzhen}\quad
  \small\arxivaffiliation{4}{Hong Kong Baptist University}\\[2pt]
  \small\arxivaffiliation{5}{Independent Researcher}\quad
  \small\arxivaffiliation{6}{Harbin Institute of Technology}\\[2pt]
  \small\arxivaffiliation{7}{The Chinese University of Hong Kong, Shenzhen}\quad
  \small\arxivaffiliation{8}{University of Chinese Academy of Sciences}\\[2pt]
  \small\arxivaffiliation{9}{National Key Laboratory of Smart Farm Technologies and Systems}%
}
\hypersetup{
  pdftitle={AffineUp: Rethinking Feature Upsampling through Supervision and Representation},
  pdfauthor={Yiming Ma, Lixu Wang, Jianzhi Teng, Xiongwei Zhao, Peng Gao, Xinjie Li, Yudie Liu, Lionel Z. Wang, Bin Chen}
}

\makeatletter
\patchcmd{\@maketitle}{\vspace*{24pt}}{\vspace*{12pt}}{}{}
\patchcmd{\@maketitle}{\vspace*{12pt}\end{center}}{\vspace*{5pt}\end{center}}{}{}
\makeatother

\begin{document}
\maketitle
\begingroup
\renewcommand{\thefootnote}{*}
\footnotetext[1]{Corresponding authors: Lionel Z. Wang and Bin Chen.\\
  \href{mailto:zhe-leo.wang@connect.polyu.hk}{zhe-leo.wang@connect.polyu.hk},
  \href{mailto:chenbin2020@hit.edu.cn}{chenbin2020@hit.edu.cn}}
\endgroup
\begin{abstract}
Vision foundation models (VFMs) provide strong representations for dense prediction tasks, yet their coarse patch grids require feature upsamplers to recover pixel-level spatial detail. Existing self-supervised upsamplers face two fundamental limitations in how training supervision is constructed and how features are reconstructed. First, extracting high-resolution proxy targets from local image crops alters global self-attention context and positional encodings, causing the same pixel to receive conflicting target features across different crop windows. Second, mainstream reconstruction operators aggregate coarse source tokens using nonnegative, unit-sum weights, which confines every upsampled feature to the convex hull of the source tokens and blurs sharp semantic boundaries. We propose \textbf{AffineUp} to address both limitations. To construct spatially detailed training supervision, we combine native-grid features, cross-scale features, and density-matched local-crop features from a frozen backbone. This hybrid reference combines full-image context with local spatial detail. To break the convex-hull barrier while preserving the frozen VFM embedding space, we introduce a lightweight bounded affine reconstruction head that pairs dual positive and negative attention branches over the same frozen value tokens, relaxing nonnegative interpolation into a bounded affine combination. Extensive experiments across frozen-readout and task-trained benchmarks show that AffineUp consistently improves semantic segmentation, monocular depth estimation, and visual correspondence across diverse vision~\mbox{backbones.}
\end{abstract}

\section{Introduction}
\label{sec:introduction}

Vision foundation models (VFMs), such as DINOv2~\cite{dinov2}, CLIP~\cite{clip}, SigLIP~2~\cite{siglip2}, and MAE~\cite{mae}, learn rich, transferable visual representations that support a wide range of downstream tasks, including semantic segmentation~\cite{maskclip,denseclip,stego,lseg,clipseg}, monocular depth estimation~\cite{depthanything,dpt,depthanythingv2}, and visual correspondence~\cite{amir2021deepvit,sd_dino,dift,roma}.
Vision Transformers (ViTs)~\cite{vit} are a common backbone for VFMs~\cite{dinov2,mae,ibot,ijepa,siglip}. These pretrained models are often used as frozen feature extractors for downstream tasks~\cite{dino,dinov2,dinov3,featup,scalingonscales,wang2025split}. However, their patch-based outputs form coarse feature grids that lack the spatial resolution needed for pixel-level prediction~\cite{lift,anyup}, limiting detail at object boundaries and fine structures~\cite{featup,loftup}.
To bridge this resolution gap without fine-tuning the backbone, learnable feature upsamplers such as FeatUp~\cite{featup}, LoftUp~\cite{loftup}, JAFAR~\cite{jafar}, and AnyUp~\cite{anyup} have been proposed to reconstruct dense feature maps from coarse tokens.

Despite rapid progress, existing self-supervised upsamplers face a fundamental limitation in \emph{how training supervision is constructed}.
Since ground-truth high-resolution features are unavailable for frozen backbones, task-agnostic upsamplers must construct training targets from proxy signals derived from the frozen encoder itself~\cite{featup,lift,loftup,anyup}.
Early efforts such as FeatUp~\cite{featup} enforce multi-view consistency by downsampling predicted dense features back to low resolution, which provides only an indirect constraint on fine spatial locations~\cite{loftup}.
LoftUp~\cite{loftup} introduces external class-agnostic masks (e.g., SAM~\cite{sam}) and self-distillation, making target quality heavily reliant on external mask priors.
JAFAR~\cite{jafar} supervises upsampling at low resolutions and small scaling ratios, assuming the learned operator generalizes to finer grids without direct high-resolution guidance.
More recently, AnyUp~\cite{anyup} obtains direct spatial supervision from high-resolution local crops. It improves segmentation and depth estimation over earlier learned upsamplers when evaluated with readouts pretrained on native features. However, encoding local crops changes the encoder's surrounding context~\cite{transformer,Ma_2026_CVPR,featsharp} and positional coordinates~\cite{vit,denoisingvit}, so the same image location can receive different target features across crop windows.
Our paired-crop diagnostic (Appendix~\ref*{sec:crop_diagnostic}, Table~\ref*{tab:crop_consistency}) shows that these differing targets impose an irreducible reconstruction error when one prediction is matched to both views. This motivates combining local-crop detail with references that retain full-image context.

Beyond training supervision, convex aggregation prevents an upsampler from reconstructing features outside the source-token convex hull~\cite{boyd2004convex}. Methods such as JAFAR and AnyUp~\cite{jafar,anyup} preserve the source feature channels by combining coarse tokens with nonnegative weights that sum to one. Learning better aggregation weights can improve reconstruction within this hull, but cannot expand the set of reachable features~\cite{boyd2004convex}.
Consequently, convex aggregation inevitably dampens extreme activations and blurs sharp semantic transitions.
Our reachability analysis with a frozen DINOv2 encoder and linear readout identifies misclassified pixels for which no convex combination of the source tokens yields the correct class (Appendix~\ref*{sec:convex_diagnostic}, Table~\ref*{tab:convex_reachability}).

We address both limitations in \textbf{AffineUp}.
First, we construct Hybrid Supervision by combining three references from a frozen backbone: native-grid features, cross-scale features, and density-matched local-crop features. The full-image references provide global context, while the local-crop reference adds spatial detail. We align all three feature maps to a common spatial grid and fuse them using fixed weights.
Second, to break the convex-hull barrier without introducing heavy channel-transforming decoders that distort the native VFM space, we replace single-branch nonnegative aggregation with a bounded affine reconstruction head.
Specifically, AffineUp pairs dual positive and negative attention branches over the same frozen value tokens, relaxing nonnegative interpolation into a \emph{bounded affine combination} (signed weights summing to one) that enables controlled feature extrapolation across sharp boundaries with minimal parameter overhead.

In summary, our main contributions are threefold:
\begin{itemize}
  \item We identify and empirically diagnose two key bottlenecks in modern feature upsampling: context-inconsistent supervision caused by local crop targets, and the convex-hull expressive ceiling imposed by nonnegative token~\mbox{aggregation.}
  \item We propose Hybrid Supervision, which combines native-grid, cross-scale, and density-matched local-crop features to provide complementary global context and local spatial detail for feature upsampling.
  \item We introduce a lightweight bounded affine reconstruction head that expands the output space from the convex hull to bounded affine combinations while preserving the frozen VFM feature space, achieving consistent improvements across semantic segmentation, monocular depth estimation, and multi-backbone benchmarks.
\end{itemize}

\begin{figure*}[t]
\centering
\includegraphics[width=\textwidth]{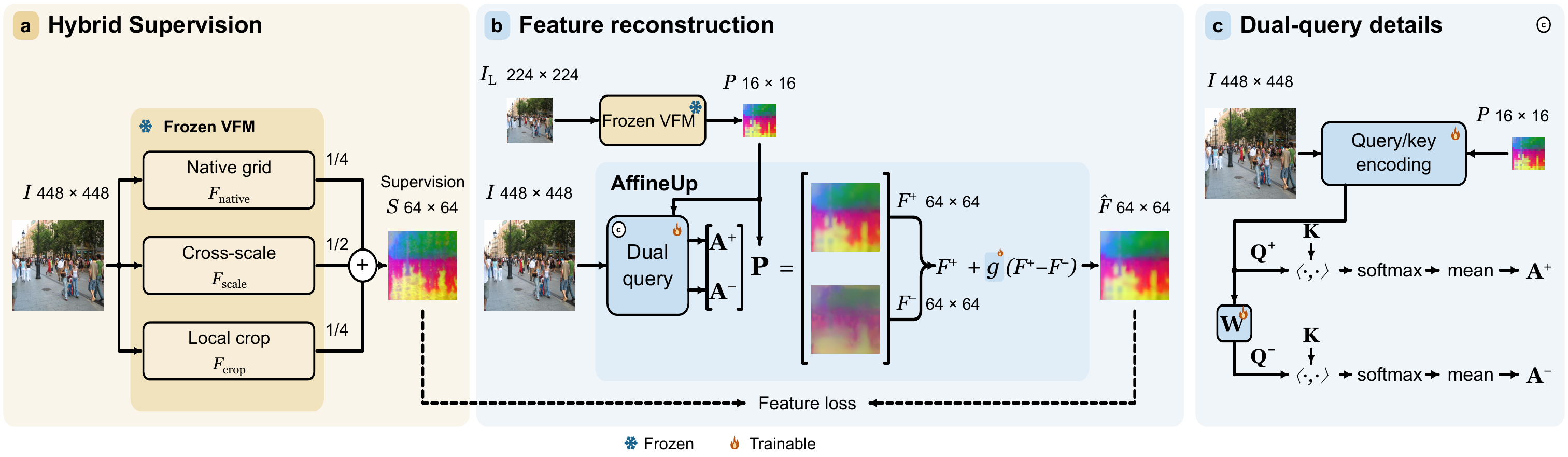}
\caption{\textbf{Overview of AffineUp.} (a) Hybrid Supervision combines aligned native-grid, cross-scale, and local-crop features into a dense training target. (b) Two attention branches aggregate unchanged source values; a bounded gate combines their outputs to permit extrapolation beyond the convex hull. (c) The branches share keys and use linearly related queries. Blue modules are trainable; yellow modules are frozen. Dashed lines indicate training supervision. Inference requires only coarse features and RGB guidance.}
\label{fig:method_overview}
\end{figure*}

\section{Related Work}
\label{sec:related_work}

\subsection{Feature Upsampling}
\label{sec:rw_upsampling}

Learnable feature upsamplers recover dense representations from coarse Vision Foundation Model (VFM) tokens using either nonlinear feature decoders~\cite{lift,loftup} or token reassembly operators~\cite{featup,jafar,anyup,naf}.
While coordinate-based and convolutional decoders~\cite{lift,loftup} can synthesize new feature values, transforming the channel space often perturbs the frozen backbone's native embedding geometry~\cite{anyup}.
Token-reassembly methods include joint bilateral filtering~\cite{jbu2007,featup,upsampleanything} and attention-based aggregation~\cite{jafar,anyup,naf}, with variants incorporating 3D ray guidance~\cite{raysup} or regularized inverse formulations~\cite{wrc}.
Their reconstruction constraints differ: JAFAR and AnyUp aggregate unchanged complete value vectors with nonnegative, unit-sum weights, confining outputs to the source-token convex hull~\cite{boyd2004convex}; head-specific mixing and learned filtering~\cite{carafe,sapa,fade} require separate analysis.
AffineUp retains the original value channels while relaxing the convex restriction through a bounded affine combination.

\subsection{Training Supervision for Feature Upsampling}
\label{sec:rw_supervision}

In the absence of ground-truth high-resolution features, self-supervised upsamplers construct proxy targets from the frozen encoder via multi-view reconstruction~\cite{featup,featsharp}, mask-guided distillation~\cite{loftup}, cross-scale downsampling~\cite{lift,jafar,naf}, or high-resolution local cropping~\cite{anyup,wrc}.
Multi-view and cross-scale objectives optimize reconstruction indirectly or at reduced resolutions, whereas distillation methods~\cite{loftup} depend on external segmentation masks~\cite{sam}.
To obtain direct high-resolution targets, AnyUp~\cite{anyup} and multi-view fusion methods~\cite{featsharp,hrdv2,wrc} extract features from local crops or tiles, yet restricting the encoder's field of view alters global self-attention context and causes inconsistent supervision across overlapping regions.
We combine local-crop features with native-grid and cross-scale features from the same frozen backbone, forming a hybrid reference that brings together local detail and full-image context without learning an additional fusion module.

\section{Method}
\label{sec:method}
Figure~\ref{fig:method_overview} summarizes AffineUp. Hybrid Supervision combines aligned native-grid, cross-scale, and local-crop features from a frozen encoder into a dense training target. An RGB-guided bounded affine upsampler learns to reconstruct this target from coarse features while preserving the original value channels. We first describe the construction of training supervision, and then derive the reconstruction rule and its parameterization.

\begin{figure*}[t]
\centering
\includegraphics[width=\textwidth]{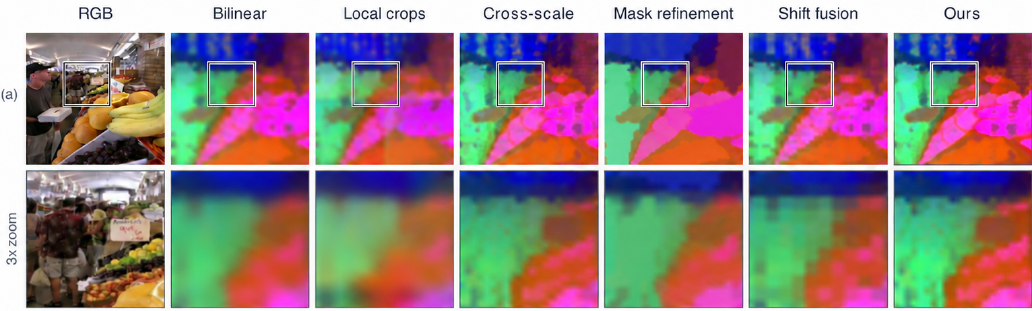}
\caption{\textbf{Feature visualization of training supervision.} The first row compares six supervision constructions on one scene. The second row shows the boxed regions at approximately $3\times$ magnification. Figure~\ref*{fig:supervision_full} shows both scenes.}
\label{fig:supervision_features}
\end{figure*}

\subsection{Training Supervision}
\label{sec:supervision}

Without high-resolution feature ground truth, we construct supervision from frozen encoder features. We compare several constructions, combine their complementary strengths through Hybrid Supervision, and quantify their task-balanced performance using TRER.

\subsubsection{Revisiting Existing Training Supervision}
\label{sec:supervision_revisit}

We compare five supervision constructions and our fusion using the same frozen DINOv2-S/14 encoder. All feature maps are aligned to a $64\times64$ grid in full-image coordinates. Native-grid interpolation bilinearly upsamples full-image features to give the TRER baseline, $F_{\mathrm{base}}=F_{\mathrm{native}}$.

Local-crop supervision~\cite{anyup,wrc,raysup} stitches independently encoded regions into $F_{\mathrm{crop}}$, preserving each crop's context and positional coordinates. Cross-scale supervision~\cite{lift,jafar,naf} encodes the enlarged full image as $F_{\mathrm{scale}}$ at the same sampling density. Mask refinement uses SAM~\cite{sam} to refine features within regions, following LoftUp's first stage~\cite{loftup}. Shift fusion~\cite{hrdv2} averages aligned features from shifted views.

\begin{figure}[t]
\centering
\includegraphics[width=\linewidth]{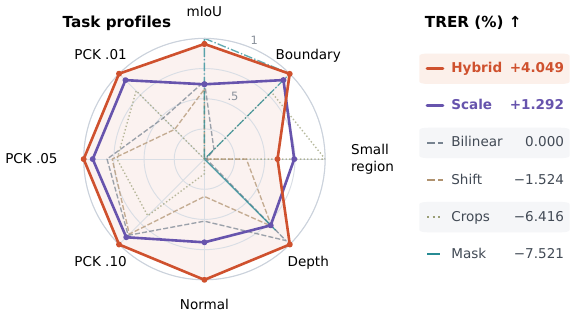}
\caption{\textbf{Complementary strengths of training supervision.} Each radar axis is independently min--max normalized over the six constructions, with larger radii indicating better performance. The ranking reports original TRER values. Full metrics and fusion ablations appear in Tables~\ref*{tab:reference} and~\ref*{tab:ablation}.}
\label{fig:supervision_radar}
\end{figure}

Mask refinement leads in mIoU and boundary accuracy, local crops in small-region accuracy, and Hybrid Supervision in depth, normals, and correspondence (Figures~\ref{fig:supervision_radar} and~\ref{fig:supervision_features}). Appendix~\ref*{sec:reference_details} details the constructions. Tables~\ref*{tab:reference} and~\ref*{tab:ablation} report full metrics and fusion ablations, including a read-only dense-query reference.

\subsubsection{Hybrid Supervision}
\label{sec:hybrid_supervision}

The complementary strengths of individual sources motivate Hybrid Supervision~\cite{meid}. We combine aligned native-grid, cross-scale, and density-matched local-crop features from the same frozen encoder:
\begin{equation}
\begin{aligned}
S_{\mathrm{hybrid}}(I)={}\tfrac14F_{\mathrm{native}}(I)+\tfrac12F_{\mathrm{scale}}(I) +\tfrac14F_{\mathrm{crop}}(I).
\end{aligned}
\label{eq:selected_fusion}
\end{equation}

We select these fixed weights using TRER on an independent multi-task development set sampled from the training splits of ADE20K, NYUv2, and SPair-71k. The development set contains 200 ADE20K images, 81 NYUv2 images, and 648 SPair-71k pairs (36 per category). Development readouts for NYUv2 are fitted on the remaining 714 training images; final benchmark readouts use all 795 training images. We fix the selected weights before final evaluation. The three-source mixture achieves a full-benchmark TRER of 4.049, close to the best four-source result of 4.122, while reducing the complexity of supervision generation by omitting the additional dense-query reference. Table~\ref*{tab:ablation} reports component ablations and alternative weights.

We directly average the final-layer-normalized source features~\cite{layernorm} without additional normalization or a learned fusion module. The fixed weights are shared across images. Hybrid Supervision is generated only during training. At inference, AffineUp requires only coarse features and RGB~\mbox{guidance.}

\subsubsection{Task-balanced Relative Error Reduction}
\label{sec:trer_selection}

Task-balanced Relative Error Reduction (TRER) compares segmentation, depth, normals, and correspondence. For endpoint $k$ with score $s_k(F)$, we define $e_k(F)=100-s_k(F)$ for percentage mIoU and PCK, and $e_k(F)=s_k(F)$ for error metrics. Relative to the bilinear baseline $F_{\mathrm{base}}$, TRER is
\begin{equation}
\operatorname{TRER}(F)=\tfrac{100}{4}
\sum_{t=1}^{4}\tfrac{1}{|\mathcal M_t|}
\sum_{k\in\mathcal M_t}\!\Bigl(1-\frac{e_k(F)}{e_k(F_{\mathrm{base}})}\Bigr),
\label{eq:trer}
\end{equation}
where $\mathcal M_t$ contains the endpoints for task $t$: three segmentation endpoints (mIoU, boundary error, and small-region error), depth RMSE, mean normal error, or three correspondence endpoints (PCK at 0.10, 0.05, and 0.01). We first compute dataset-level metrics, then average relative error reductions within each task and across tasks. Each task has weight $1/4$, regardless of its number of endpoints. The baseline scores zero; positive scores indicate improvement. Appendix~\ref*{sec:trer_details} gives the full calculation and a numerical~\mbox{example.}

\begin{figure}[t]
\centering
\includegraphics[width=\linewidth]{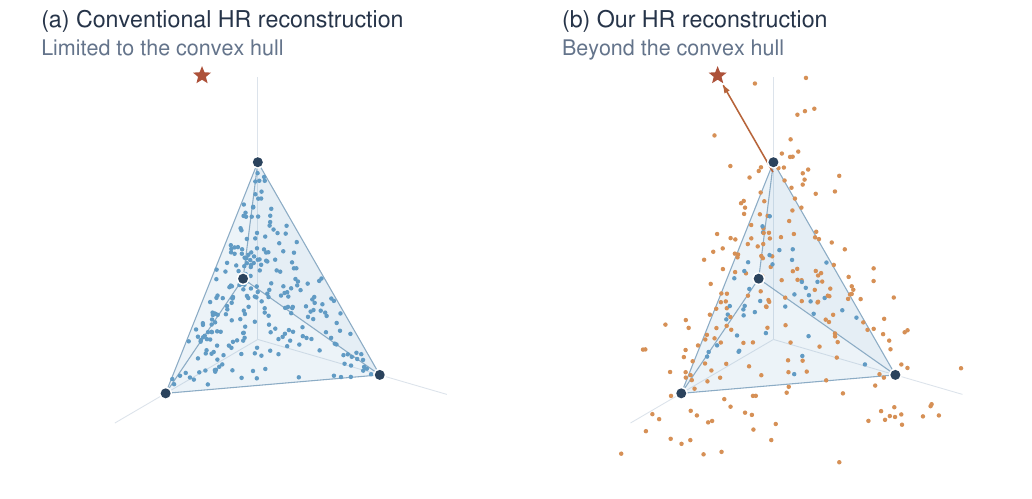}
\caption{\textbf{High-resolution feature reconstruction within and beyond the convex hull.} Both panels use the same synthetic 3D input features (dark vertices); the blue polytope is their convex hull. Blue dots represent reconstructed feature samples inside this hull. Convex aggregation keeps all outputs inside, whereas bounded affine aggregation can also produce outputs outside (orange dots), making the starred target reachable. The arrow \mbox{illustrates extrapolation.}}
\label{fig:affine_geometry}
\end{figure}

\subsection{Bounded Affine Feature Reconstruction}
\label{sec:affine_reconstruction}

\smallskip\noindent\textbf{Motivation.}
While training supervision defines the target features, the reconstruction rule determines what the upsampler can represent. Convex token-reassembly methods, including JAFAR and AnyUp~\cite{jafar,anyup}, aggregate unchanged input features $\mathbf p_j\in\mathbb R^C$ using nonnegative \mbox{normalized weights:}
\begin{equation}
\hat{\mathbf f}_i=\sum_{j\in\mathcal S_i}a_{ij}\mathbf p_j,
\quad a_{ij}\geq0,\quad\sum_{j\in\mathcal S_i}a_{ij}=1,
\label{eq:convex_reconstruction}
\end{equation}
where $\mathcal S_i$ indexes candidate source tokens for output location $i$. Every output lies in $\operatorname{conv}\{\mathbf p_j:j\in\mathcal S_i\}$~\cite{boyd2004convex}; better training can improve the weights $a_{ij}$, but it cannot expand this reachable set.

This formulation has two limitations. First, restricting $\mathcal S_i$ to a local window excludes helpful tokens elsewhere in the image. Second, even with global access, nonnegative averaging cannot cancel shared background components mixed into coarse tokens. For instance, if $\mathbf p_1=0.8\mathbf a+0.2\mathbf b$ and $\mathbf p_2=0.4\mathbf a+0.6\mathbf b$, no convex combination can isolate $\mathbf a$, whereas the affine combination $1.5\mathbf p_1-0.5\mathbf p_2=\mathbf a$ recovers it exactly. Motivated by this property, we introduce bounded affine reconstruction, which pairs global token access with a controlled relaxation of nonnegativity (Figure~\ref{fig:affine_geometry}).

\smallskip\noindent\textbf{Two weight distributions over shared features.}
RGB guidance supplies high-resolution queries, while keys combine RGB and coarse features~\cite{anyup}. We form a second query branch as $\mathbf Q^-=\mathbf Q^+\mathbf W^\top$. Both branches share keys and attend to all source tokens using scaled dot-product attention~\cite{transformer}:
\begin{equation}
a_{ij}^{\pm,(h)}=\operatorname{softmax}_j\!\left(
\frac{\langle\mathbf q_i^{\pm,(h)},\mathbf k_j^{(h)}\rangle}{\sqrt{d_h}}\right).
\label{eq:dual_weights}
\end{equation}
Here $h$ indexes four heads with $d_h=32$ channels each; $\mathbf Q^\pm$ stack the 128-channel queries as rows before head splitting. We initialize the bias-free $128\times128$ matrix $\mathbf W$ orthogonally~\cite{saxe2014} and the gate parameter $\gamma$ to zero, giving $g=0.25$ initially. The added matrix and scalar contain 16,385 parameters. The matrices $\mathbf A^\pm$ contain head-averaged weights $a_{ij}^\pm=\tfrac14\sum_{h=1}^4a_{ij}^{\pm,(h)}$. Flattening $P$ with $N$ source tokens gives $\mathbf P\in\mathbb R^{N\times C}$, with rows $\mathbf p_j^\top$. The branch maps are $F^\pm=\operatorname{reshape}(\mathbf A^\pm\mathbf P)$.

\newcommand{\resultunc}[1]{{\fontsize{4.5}{4.5}\selectfont\makebox[3.7em][l]{\if\relax\detokenize{#1}\relax\else$\mathord{\pm}$#1\fi}}}
\setcounter{dbltopnumber}{3}

\begin{table*}[t]
\centering
\scriptsize
\setlength{\tabcolsep}{4pt}
\renewcommand{\arraystretch}{1.10}
\balancedtable{20}{lrrrrrrrrrr}{
\toprule
Method & \multicolumn{3}{c}{ADE20K} & \multicolumn{2}{c}{NYUv2 depth} & NYUv2 normals & \multicolumn{3}{c}{SPair-71k} & Overall \\
\cmidrule(lr){2-4}\cmidrule(lr){5-6}\cmidrule(lr){7-7}\cmidrule(lr){8-10}\cmidrule(l){11-11}
 & mIoU $\uparrow$ & Bnd. $\downarrow$ & Small $\downarrow$ & RMSE $\downarrow$ & $\delta_1$ $\uparrow$ & Mean $\downarrow$ & PCK .10 $\uparrow$ & .05 $\uparrow$ & .01 $\uparrow$ & TRER $\uparrow$ \\
\midrule
Bilinear & 39.7300\resultunc{} & 50.2800\rlap{$^{\mathrm{r}}$}\resultunc{} & 78.6500\rlap{$^{\mathrm{r}}$}\resultunc{} & 0.5060\resultunc{} & 81.6000\resultunc{} & 24.3900\rlap{$^{\mathrm{r}}$}\resultunc{} & \underline{54.3600}\rlap{$^{\mathrm{r}}$}\resultunc{} & \underline{38.2000}\rlap{$^{\mathrm{r}}$}\resultunc{} & \underline{4.7800}\rlap{$^{\mathrm{r}}$}\resultunc{} & 0.0000\resultunc{} \\
\mbox{\hyperlink{cite.featup}{FeatUp-JBU}\hspace{0.5em}{\scriptsize\textcolor{black!65}{ICLR'24}}} & 40.1900\resultunc{} & 47.6900\rlap{$^{\mathrm{r}}$}\resultunc{} & 81.1400\rlap{$^{\mathrm{r}}$}\resultunc{} & 0.5040\resultunc{} & 81.8000\resultunc{} & 27.7800\rlap{$^{\mathrm{r}}$}\resultunc{} & 50.6200\rlap{$^{\mathrm{r}}$}\resultunc{} & 33.3400\rlap{$^{\mathrm{r}}$}\resultunc{} & 4.2500\rlap{$^{\mathrm{r}}$}\resultunc{} & -4.5315\resultunc{} \\
\mbox{\hyperlink{cite.jafar}{JAFAR}\hspace{0.5em}{\scriptsize\textcolor{black!65}{NeurIPS'25}}} & 39.0600\resultunc{} & 46.0300\rlap{$^{\mathrm{r}}$}\resultunc{} & 77.6300\rlap{$^{\mathrm{r}}$}\resultunc{} & 0.5030\resultunc{} & 81.5000\resultunc{} & 24.0900\rlap{$^{\mathrm{r}}$}\resultunc{} & 46.4600\rlap{$^{\mathrm{r}}$}\resultunc{} & 27.2100\rlap{$^{\mathrm{r}}$}\resultunc{} & 3.0500\rlap{$^{\mathrm{r}}$}\resultunc{} & -1.9002\resultunc{} \\
\mbox{\hyperlink{cite.loftup}{LoftUp}\hspace{0.5em}{\scriptsize\textcolor{black!65}{ICCV'25}}} & 4.2700\resultunc{} & 70.5400\rlap{$^{\mathrm{r}}$}\resultunc{} & 81.2200\rlap{$^{\mathrm{r}}$}\resultunc{} & 0.7650\resultunc{} & 80.2000\resultunc{} & 32.6100\rlap{$^{\mathrm{r}}$}\resultunc{} & 43.7600\rlap{$^{\mathrm{r}}$}\resultunc{} & 26.5500\rlap{$^{\mathrm{r}}$}\resultunc{} & 3.4200\rlap{$^{\mathrm{r}}$}\resultunc{} & -33.3805\resultunc{} \\
\mbox{\hyperlink{cite.anyup}{AnyUp}\hspace{0.5em}{\scriptsize\textcolor{black!65}{ICLR'26}}} & 40.8300\resultunc{} & \underline{44.9900}\rlap{$^{\mathrm{r}}$}\resultunc{} & \underline{77.4800}\rlap{$^{\mathrm{r}}$}\resultunc{} & 0.4980\resultunc{} & 82.2000\resultunc{} & \underline{23.1500}\rlap{$^{\mathrm{r}}$}\resultunc{} & 45.9900\rlap{$^{\mathrm{r}}$}\resultunc{} & 27.9100\rlap{$^{\mathrm{r}}$}\resultunc{} & 3.2700\rlap{$^{\mathrm{r}}$}\resultunc{} & -0.2289\resultunc{} \\
\mbox{\hyperlink{cite.naf}{NAF}\hspace{0.5em}{\scriptsize\textcolor{black!65}{CVPR'26}}} & \underline{41.6000}\rlap{$^{\mathrm{r}}$}\resultunc{} & 45.1800\rlap{$^{\mathrm{r}}$}\resultunc{} & 79.4700\rlap{$^{\mathrm{r}}$}\resultunc{} & \underline{0.4520}\rlap{$^{\mathrm{r}}$}\resultunc{} & \underline{84.4000}\rlap{$^{\mathrm{r}}$}\resultunc{} & 23.3600\rlap{$^{\mathrm{r}}$}\resultunc{} & 51.9600\rlap{$^{\mathrm{r}}$}\resultunc{} & 33.8900\rlap{$^{\mathrm{r}}$}\resultunc{} & 4.5600\rlap{$^{\mathrm{r}}$}\resultunc{} & \underline{3.7020}\resultunc{} \\
\mbox{\hyperlink{cite.raysup}{RaysUp}\hspace{0.5em}{\scriptsize\textcolor{black!65}{ECCV'26}}} & 40.8700\rlap{$^{\mathrm{r}}$}\resultunc{} & 46.7300\rlap{$^{\mathrm{r}}$}\resultunc{} & 79.2300\rlap{$^{\mathrm{r}}$}\resultunc{} & \underline{0.4520}\rlap{$^{\mathrm{r}}$}\resultunc{} & \underline{84.4000}\rlap{$^{\mathrm{r}}$}\resultunc{} & 23.4800\rlap{$^{\mathrm{r}}$}\resultunc{} & 48.6800\rlap{$^{\mathrm{r}}$}\resultunc{} & 30.0400\rlap{$^{\mathrm{r}}$}\resultunc{} & 3.6900\rlap{$^{\mathrm{r}}$}\resultunc{} & 2.0525\resultunc{} \\
\rowcolor{cvprblue!7}
\textbf{AffineUp (ours)} & \textbf{42.8400}\resultunc{0.1970} & \textbf{44.1600}\resultunc{0.1450} & \textbf{75.5100}\resultunc{0.0380} & \textbf{0.4430}\resultunc{0.0005} & \textbf{85.1000}\resultunc{0.2490} & \textbf{23.0000}\resultunc{0.0280} & \textbf{56.0900}\resultunc{0.1770} & \textbf{40.2600}\resultunc{0.0140} & \textbf{6.7200}\resultunc{0.0150} & \textbf{7.0779}\resultunc{0.0280} \\
\bottomrule
}
\caption{\textbf{Dense-task evaluation with frozen readouts.} Evaluation uses DINOv2-S/14 at $448\times448$ resolution with readouts pretrained on native features. Superscript $\mathrm{r}$ marks reproduced baseline metrics. Other baseline metrics come from published papers, including LoftUp's 4.27 mIoU with a frozen readout~\cite{anyup}. TRER uses the source metrics and the Bilinear baseline. In Tables 1--4, our results are reported as mean $\pm$ standard deviation over three random seeds. Bold and underline mark best and second best. These conventions apply to later~\mbox{tables.}}
\label{tab:dense_comparison}
\end{table*}

\begin{table*}[t]
\centering
\scriptsize
\setlength{\tabcolsep}{6pt}
\renewcommand{\arraystretch}{1.10}
\balancedtable{16}{lrrrrrrrr}{
\toprule
Method & \multicolumn{3}{c}{Segmentation mIoU $\uparrow$} & \multicolumn{2}{c}{NYUv2 absolute depth} & \multicolumn{2}{c}{NYUv2 relative depth} & NYUv2 normals \\
\cmidrule(lr){2-4}\cmidrule(lr){5-6}\cmidrule(lr){7-8}\cmidrule(l){9-9}
 & COCO & VOC & ADE20K & RMSE $\downarrow$ & $\delta_1$ $\uparrow$ & RMSE $\downarrow$ & $\delta_1$ $\uparrow$ & RMSE $\downarrow$ \\
\midrule
Bilinear & 59.4800\resultunc{} & 81.4300\resultunc{} & 40.5400\resultunc{} & 0.4925\resultunc{} & 80.8100\resultunc{} & 0.3582\resultunc{} & 91.1200\resultunc{} & 32.7000\resultunc{} \\
\mbox{\hyperlink{cite.featup}{FeatUp-JBU}\hspace{0.5em}{\scriptsize\textcolor{black!65}{ICLR'24}}} & 61.9500\resultunc{} & 83.3700\resultunc{} & 42.1900\resultunc{} & 0.4816\resultunc{} & 81.5600\resultunc{} & 0.3413\resultunc{} & 91.9300\resultunc{} & 32.6900\resultunc{} \\
\mbox{\hyperlink{cite.jafar}{JAFAR}\hspace{0.5em}{\scriptsize\textcolor{black!65}{NeurIPS'25}}} & 61.8200\resultunc{} & 84.3600\resultunc{} & 42.0600\resultunc{} & 0.4906\resultunc{} & 80.5200\resultunc{} & 0.3481\resultunc{} & 91.8000\resultunc{} & 31.5400\resultunc{} \\
\mbox{\hyperlink{cite.loftup}{LoftUp}\hspace{0.5em}{\scriptsize\textcolor{black!65}{ICCV'25}}} & 62.1500\resultunc{} & 83.6900\resultunc{} & 42.0200\resultunc{} & 0.4847\resultunc{} & 81.2700\resultunc{} & 0.3478\resultunc{} & 91.6600\resultunc{} & 33.9400\resultunc{} \\
\mbox{\hyperlink{cite.anyup}{AnyUp}\hspace{0.5em}{\scriptsize\textcolor{black!65}{ICLR'26}}} & 62.1600\resultunc{} & 84.0000\resultunc{} & 42.4300\resultunc{} & 0.4755\resultunc{} & 82.1600\resultunc{} & \underline{0.3378}\resultunc{} & 92.3300\resultunc{} & \underline{31.1700}\resultunc{} \\
\mbox{\hyperlink{cite.naf}{NAF}\hspace{0.5em}{\scriptsize\textcolor{black!65}{CVPR'26}}} & 62.1700\rlap{$^{\mathrm{r}}$}\resultunc{} & \underline{84.6700}\rlap{$^{\mathrm{r}}$}\resultunc{} & \underline{42.7000}\rlap{$^{\mathrm{r}}$}\resultunc{} & 0.4664\rlap{$^{\mathrm{r}}$}\resultunc{} & 83.1200\rlap{$^{\mathrm{r}}$}\resultunc{} & 0.3467\rlap{$^{\mathrm{r}}$}\resultunc{} & 91.7900\rlap{$^{\mathrm{r}}$}\resultunc{} & 31.7300\rlap{$^{\mathrm{r}}$}\resultunc{} \\
\mbox{\hyperlink{cite.raysup}{RaysUp}\hspace{0.5em}{\scriptsize\textcolor{black!65}{ECCV'26}}} & \underline{62.2500}\rlap{$^{\mathrm{r}}$}\resultunc{} & 84.3300\rlap{$^{\mathrm{r}}$}\resultunc{} & 42.3100\rlap{$^{\mathrm{r}}$}\resultunc{} & \underline{0.4622}\rlap{$^{\mathrm{r}}$}\resultunc{} & \underline{83.6600}\rlap{$^{\mathrm{r}}$}\resultunc{} & 0.3384\rlap{$^{\mathrm{r}}$}\resultunc{} & \underline{92.3800}\rlap{$^{\mathrm{r}}$}\resultunc{} & 31.2600\rlap{$^{\mathrm{r}}$}\resultunc{} \\
\rowcolor{cvprblue!7}
\textbf{AffineUp (ours)} & \textbf{63.0300}\resultunc{0.5810} & \textbf{85.3800}\resultunc{0.0170} & \textbf{44.9000}\resultunc{0.0140} & \textbf{0.4337}\resultunc{0.0015} & \textbf{85.3600}\resultunc{0.0670} & \textbf{0.3012}\resultunc{0.0015} & \textbf{93.8300}\resultunc{0.5730} & \textbf{29.6400}\resultunc{0.0850} \\
\bottomrule
}
\caption{\textbf{Dense-task evaluation with task-trained readouts.} Evaluation uses DINOv2-S/14, with segmentation probes trained at $448\times448$ and depth and normal readouts trained under the Probe3D protocol~\cite{probe3d} at $224\times224$.}
\label{tab:published_fitted}
\end{table*}

\begin{table*}[t]
\centering
\scriptsize
\setlength{\tabcolsep}{6pt}
\renewcommand{\arraystretch}{1.10}
\balancedtable{18}{lrrrrrrrrr}{
\toprule
Method & \multicolumn{3}{c}{DINOv2} & \multicolumn{3}{c}{SigLIP} & \multicolumn{3}{c}{DeiT} \\
\cmidrule(lr){2-4}\cmidrule(lr){5-7}\cmidrule(l){8-10}
 & mIoU $\uparrow$ & Abs. $\downarrow$ & Rel. $\downarrow$ & mIoU $\uparrow$ & Abs. $\downarrow$ & Rel. $\downarrow$ & mIoU $\uparrow$ & Abs. $\downarrow$ & Rel. $\downarrow$ \\
\midrule
Bilinear & 59.4800\resultunc{} & 0.4925\resultunc{} & 0.3582\resultunc{} & 51.6400\rlap{$^{\mathrm{r}}$}\resultunc{} & 0.6482\rlap{$^{\mathrm{r}}$}\resultunc{} & 0.5106\rlap{$^{\mathrm{r}}$}\resultunc{} & 50.6500\rlap{$^{\mathrm{r}}$}\resultunc{} & 0.6138\rlap{$^{\mathrm{r}}$}\resultunc{} & 0.4805\rlap{$^{\mathrm{r}}$}\resultunc{} \\
\shortstack[l]{\hyperlink{cite.anyup}{AnyUp}\hspace{0.5em}{\scriptsize\textcolor{black!65}{ICLR'26}}\\(DINOv2-S)} & 62.1600\resultunc{} & 0.4755\resultunc{} & \underline{0.3378}\resultunc{} & 58.5100\resultunc{} & 0.9111\resultunc{} & 0.5780\resultunc{} & 53.9300\resultunc{} & 0.6467\resultunc{} & 0.4970\resultunc{} \\
\shortstack[l]{\hyperlink{cite.anyup}{AnyUp}\hspace{0.5em}{\scriptsize\textcolor{black!65}{ICLR'26}}\\(multi-backbone)} & 62.0400\resultunc{} & 0.4767\resultunc{} & 0.3392\resultunc{} & \underline{59.5200}\resultunc{} & 0.9088\resultunc{} & 0.5776\resultunc{} & \textbf{54.8300}\resultunc{} & 0.6418\resultunc{} & 0.4886\resultunc{} \\
\mbox{\hyperlink{cite.naf}{NAF}\hspace{0.5em}{\scriptsize\textcolor{black!65}{CVPR'26}}} & 62.1700\rlap{$^{\mathrm{r}}$}\resultunc{} & 0.4664\rlap{$^{\mathrm{r}}$}\resultunc{} & 0.3467\rlap{$^{\mathrm{r}}$}\resultunc{} & 57.2900\rlap{$^{\mathrm{r}}$}\resultunc{} & 0.6598\rlap{$^{\mathrm{r}}$}\resultunc{} & 0.5175\rlap{$^{\mathrm{r}}$}\resultunc{} & 53.1600\rlap{$^{\mathrm{r}}$}\resultunc{} & 0.6195\rlap{$^{\mathrm{r}}$}\resultunc{} & 0.4847\rlap{$^{\mathrm{r}}$}\resultunc{} \\
\mbox{\hyperlink{cite.raysup}{RaysUp}\hspace{0.5em}{\scriptsize\textcolor{black!65}{ECCV'26}}} & \underline{62.2500}\rlap{$^{\mathrm{r}}$}\resultunc{} & \underline{0.4622}\rlap{$^{\mathrm{r}}$}\resultunc{} & 0.3384\rlap{$^{\mathrm{r}}$}\resultunc{} & \underline{59.5200}\rlap{$^{\mathrm{r}}$}\resultunc{} & \underline{0.6285}\rlap{$^{\mathrm{r}}$}\resultunc{} & \underline{0.4885}\rlap{$^{\mathrm{r}}$}\resultunc{} & 53.8300\rlap{$^{\mathrm{r}}$}\resultunc{} & \underline{0.6020}\rlap{$^{\mathrm{r}}$}\resultunc{} & \underline{0.4642}\rlap{$^{\mathrm{r}}$}\resultunc{} \\
\rowcolor{cvprblue!7}
\textbf{AffineUp (ours)} & \textbf{63.0300}\resultunc{0.5810} & \textbf{0.4337}\resultunc{0.0015} & \textbf{0.3012}\resultunc{0.0015} & \textbf{60.5300}\resultunc{0.0430} & \textbf{0.5679}\resultunc{0.0005} & \textbf{0.4245}\resultunc{0.0002} & \underline{54.6200}\resultunc{0.0830} & \textbf{0.5811}\resultunc{0.0007} & \textbf{0.4384}\resultunc{0.0007} \\
\bottomrule
}
\caption{\textbf{Transfer across feature encoders.} Upsampler weights are frozen when transferring to DINOv2, SigLIP, and DeiT features, with task-trained readouts for COCO segmentation and NYUv2 depth. DeiT uses the non-distilled DeiT-B/16 ImageNet-1k checkpoint pretrained at $224\times224$, with final-layer patch features and ImageNet normalization.}
\label{tab:encoder_transfer}
\end{table*}

\begin{table*}[t]
\centering
\scriptsize
\setlength{\tabcolsep}{6pt}
\renewcommand{\arraystretch}{1.10}
\balancedtable{18}{lrrrrrrrrr}{
\toprule
Method & \multicolumn{3}{c}{$16\to112$} & \multicolumn{3}{c}{$32\to224$} & \multicolumn{3}{c}{$32\to112$} \\
\cmidrule(lr){2-4}\cmidrule(lr){5-7}\cmidrule(l){8-10}
 & mIoU $\uparrow$ & Abs. $\downarrow$ & Rel. $\downarrow$ & mIoU $\uparrow$ & Abs. $\downarrow$ & Rel. $\downarrow$ & mIoU $\uparrow$ & Abs. $\downarrow$ & Rel. $\downarrow$ \\
\midrule
Bilinear & 56.3800\resultunc{} & 0.4927\resultunc{} & 0.3586\resultunc{} & 59.4200\resultunc{} & 0.4606\resultunc{} & 0.3274\resultunc{} & 59.4000\resultunc{} & 0.4600\resultunc{} & 0.3273\resultunc{} \\
\mbox{\hyperlink{cite.featup}{FeatUp-JBU}\hspace{0.5em}{\scriptsize\textcolor{black!65}{ICLR'24}}} & 58.8800\resultunc{} & \underline{0.4357}\resultunc{} & \underline{0.3231}\resultunc{} & 61.9200\resultunc{} & 0.4507\resultunc{} & 0.3145\resultunc{} & 61.7600\resultunc{} & 0.4513\resultunc{} & 0.3160\resultunc{} \\
\mbox{\hyperlink{cite.jafar}{JAFAR}\hspace{0.5em}{\scriptsize\textcolor{black!65}{NeurIPS'25}}} & \underline{59.7900}\resultunc{} & 0.4871\resultunc{} & 0.3458\resultunc{} & 61.9100\resultunc{} & 0.4825\resultunc{} & 0.3489\resultunc{} & 61.6600\resultunc{} & 0.4812\resultunc{} & 0.3498\resultunc{} \\
\mbox{\hyperlink{cite.loftup}{LoftUp}\hspace{0.5em}{\scriptsize\textcolor{black!65}{ICCV'25}}} & 58.9700\resultunc{} & 0.4896\resultunc{} & 0.3533\resultunc{} & 61.6800\resultunc{} & 0.4591\resultunc{} & 0.3264\resultunc{} & 61.2000\resultunc{} & 0.4636\resultunc{} & 0.3296\resultunc{} \\
\mbox{\hyperlink{cite.anyup}{AnyUp}\hspace{0.5em}{\scriptsize\textcolor{black!65}{ICLR'26}}} & 59.6300\resultunc{} & 0.4746\resultunc{} & 0.3364\resultunc{} & \underline{62.2500}\resultunc{} & 0.4441\resultunc{} & \underline{0.3079}\resultunc{} & \textbf{62.0700}\resultunc{} & 0.4455\resultunc{} & \underline{0.3073}\resultunc{} \\
\mbox{\hyperlink{cite.naf}{NAF}\hspace{0.5em}{\scriptsize\textcolor{black!65}{CVPR'26}}} & 57.7900\rlap{$^{\mathrm{r}}$}\resultunc{} & 0.4675\rlap{$^{\mathrm{r}}$}\resultunc{} & 0.3477\rlap{$^{\mathrm{r}}$}\resultunc{} & 61.9100\rlap{$^{\mathrm{r}}$}\resultunc{} & \underline{0.4321}\rlap{$^{\mathrm{r}}$}\resultunc{} & 0.3089\rlap{$^{\mathrm{r}}$}\resultunc{} & 61.6300\rlap{$^{\mathrm{r}}$}\resultunc{} & \underline{0.4347}\rlap{$^{\mathrm{r}}$}\resultunc{} & 0.3102\rlap{$^{\mathrm{r}}$}\resultunc{} \\
\mbox{\hyperlink{cite.raysup}{RaysUp}\hspace{0.5em}{\scriptsize\textcolor{black!65}{ECCV'26}}} & 59.0800\rlap{$^{\mathrm{r}}$}\resultunc{} & 0.4634\rlap{$^{\mathrm{r}}$}\resultunc{} & 0.3394\rlap{$^{\mathrm{r}}$}\resultunc{} & 61.9500\rlap{$^{\mathrm{r}}$}\resultunc{} & 0.4326\rlap{$^{\mathrm{r}}$}\resultunc{} & 0.3094\rlap{$^{\mathrm{r}}$}\resultunc{} & 61.4500\rlap{$^{\mathrm{r}}$}\resultunc{} & 0.4356\rlap{$^{\mathrm{r}}$}\resultunc{} & 0.3118\rlap{$^{\mathrm{r}}$}\resultunc{} \\
\rowcolor{cvprblue!7}
\textbf{AffineUp (ours)} & \textbf{61.3000}\resultunc{0.2130} & \textbf{0.4344}\resultunc{0.0007} & \textbf{0.3014}\resultunc{0.0002} & \textbf{62.7800}\resultunc{0.1490} & \textbf{0.4170}\resultunc{0.0007} & \textbf{0.2941}\resultunc{0.0001} & \underline{62.0300}\resultunc{0.0630} & \textbf{0.4167}\resultunc{0.0002} & \textbf{0.2939}\resultunc{0.0007} \\
\bottomrule
}
\caption{\textbf{Transfer across input and output resolutions.} Evaluation uses task-trained readouts for COCO segmentation and NYUv2 depth. Each pair specifies the side lengths of the input and output feature grids; RGB guidance matches the output resolution.}
\label{tab:resolution_transfer}
\end{table*}

\begin{table*}[t]
\centering
\footnotesize
\setlength{\tabcolsep}{2.5pt}
\renewcommand{\arraystretch}{1.22}
\balancedtable{20}{lrrrrrrrrrr}{
\toprule
Method & Params & \multicolumn{3}{c}{$112\times112$} & \multicolumn{3}{c}{$224\times224$} & \multicolumn{3}{c}{$448\times448$} \\
\cmidrule(lr){3-5}\cmidrule(lr){6-8}\cmidrule(l){9-11}
 & (M) & ms $\downarrow$ & GFLOPs $\downarrow$ & GB $\downarrow$ & ms $\downarrow$ & GFLOPs $\downarrow$ & GB $\downarrow$ & ms $\downarrow$ & GFLOPs $\downarrow$ & GB $\downarrow$ \\
\midrule
Bilinear & \textbf{0.000000}$^{\mathrm{r}}$ & \textbf{0.143}$^{\mathrm{r}}$ & \textbf{0.034}$^{\mathrm{r}}$ & \textbf{0.020}$^{\mathrm{r}}$ & \textbf{0.180}$^{\mathrm{r}}$ & \textbf{0.135}$^{\mathrm{r}}$ & \textbf{0.079}$^{\mathrm{r}}$ & \textbf{0.562}$^{\mathrm{r}}$ & \textbf{0.539}$^{\mathrm{r}}$ & \textbf{0.312}$^{\mathrm{r}}$ \\
\mbox{\hyperlink{cite.featup}{FeatUp-JBU}\hspace{0.5em}{\scriptsize\textcolor{black!65}{ICLR'24}}} & 0.172772$^{\mathrm{r}}$ & 6.449$^{\mathrm{r}}$ & 6.351$^{\mathrm{r}}$ & 0.231$^{\mathrm{r}}$ & 23.506$^{\mathrm{r}}$ & 25.406$^{\mathrm{r}}$ & 0.896$^{\mathrm{r}}$ & 101.721$^{\mathrm{r}}$ & 101.622$^{\mathrm{r}}$ & 3.556$^{\mathrm{r}}$ \\
\mbox{\hyperlink{cite.jafar}{JAFAR}\hspace{0.5em}{\scriptsize\textcolor{black!65}{NeurIPS'25}}} & 0.628480$^{\mathrm{r}}$ & 4.360$^{\mathrm{r}}$ & 11.657$^{\mathrm{r}}$ & 0.077$^{\mathrm{r}}$ & 18.535$^{\mathrm{r}}$ & 59.151$^{\mathrm{r}}$ & 0.579$^{\mathrm{r}}$ & 107.073$^{\mathrm{r}}$ & 436.987$^{\mathrm{r}}$ & 7.214$^{\mathrm{r}}$ \\
\mbox{\hyperlink{cite.loftup}{LoftUp}\hspace{0.5em}{\scriptsize\textcolor{black!65}{ICCV'25}}} & 4.303894$^{\mathrm{r}}$ & 7.903$^{\mathrm{r}}$ & 94.364$^{\mathrm{r}}$ & 0.184$^{\mathrm{r}}$ & 46.401$^{\mathrm{r}}$ & 408.976$^{\mathrm{r}}$ & 0.846$^{\mathrm{r}}$ & 251.839$^{\mathrm{r}}$ & 2140.253$^{\mathrm{r}}$ & 8.240$^{\mathrm{r}}$ \\
\mbox{\hyperlink{cite.anyup}{AnyUp}\hspace{0.5em}{\scriptsize\textcolor{black!65}{ICLR'26}}} & 0.878080$^{\mathrm{r}}$ & 9.313$^{\mathrm{r}}$ & 11.909$^{\mathrm{r}}$ & 0.078$^{\mathrm{r}}$ & 38.631$^{\mathrm{r}}$ & 60.804$^{\mathrm{r}}$ & 0.287$^{\mathrm{r}}$ & 258.883$^{\mathrm{r}}$ & 454.118$^{\mathrm{r}}$ & 1.271$^{\mathrm{r}}$ \\
\mbox{\hyperlink{cite.naf}{NAF}\hspace{0.5em}{\scriptsize\textcolor{black!65}{CVPR'26}}} & 0.662528$^{\mathrm{r}}$ & 4.707$^{\mathrm{r}}$ & 18.412$^{\mathrm{r}}$ & 0.151$^{\mathrm{r}}$ & 14.594$^{\mathrm{r}}$ & 72.246$^{\mathrm{r}}$ & 0.448$^{\mathrm{r}}$ & 67.323$^{\mathrm{r}}$ & 288.985$^{\mathrm{r}}$ & 1.759$^{\mathrm{r}}$ \\
\mbox{\hyperlink{cite.raysup}{RaysUp}\hspace{0.5em}{\scriptsize\textcolor{black!65}{ECCV'26}}} & \underline{0.102592}$^{\mathrm{r}}$ & \underline{3.835}$^{\mathrm{r}}$ & \underline{3.241}$^{\mathrm{r}}$ & 0.135$^{\mathrm{r}}$ & \underline{10.400}$^{\mathrm{r}}$ & \underline{12.964}$^{\mathrm{r}}$ & 0.519$^{\mathrm{r}}$ & \underline{45.962}$^{\mathrm{r}}$ & \underline{51.858}$^{\mathrm{r}}$ & 2.024$^{\mathrm{r}}$ \\
\rowcolor{cvprblue!7}
\textbf{AffineUp (ours)} & 0.894465 & 4.394 & 11.871 & \underline{0.075} & 19.637 & 60.231 & \underline{0.263} & 122.432 & 444.851 & \underline{1.010} \\
\bottomrule
}
\caption{\textbf{Computational efficiency on an RTX A6000.} All methods are measured on the same GPU with batch size 1, FP32, TF32 disabled, 384 feature channels, and input grids of side length $H/14$ for output resolution $H\times H$. Costs cover a single upsampler call.}
\label{tab:efficiency}
\end{table*}

\begin{table*}[t]
\centering
\footnotesize
\setlength{\tabcolsep}{3pt}
\renewcommand{\arraystretch}{1.10}
\begin{tabularx}{\textwidth}{@{}Xcrrrrrrrrrr@{}}
\toprule
Variant & Reconstruction & \multicolumn{3}{c}{ADE20K} & \multicolumn{2}{c}{NYUv2 depth} & NYUv2 normals & \multicolumn{3}{c}{SPair-71k} & Overall \\
\cmidrule(lr){3-5}\cmidrule(lr){6-7}\cmidrule(lr){8-8}\cmidrule(lr){9-11}\cmidrule(l){12-12}
 & & mIoU $\uparrow$ & Bnd. $\downarrow$ & Small $\downarrow$ & RMSE $\downarrow$ & $\delta_1$ $\uparrow$ & Mean $\downarrow$ & PCK .10 $\uparrow$ & .05 $\uparrow$ & .01 $\uparrow$ & TRER $\uparrow$ \\
\midrule
A. Single-branch convex & $F^+$ & 40.894 & 45.897 & 77.704 & \underline{0.44803} & \underline{84.396} & \underline{23.503} & \underline{53.204} & 36.098 & 5.203 & \underline{4.30} \\
B. Dual-branch convex & $(1-g)F^+ + gF^-$ & \underline{41.097} & \underline{44.904} & \underline{77.696} & 0.45798 & 84.103 & 23.897 & 52.197 & \underline{36.104} & \underline{6.198} & 3.51 \\
\rowcolor{cvprblue!7}
\textbf{C. AffineUp} & $(1+g)F^+ - gF^-$ & \textbf{42.84} & \textbf{44.16} & \textbf{75.51} & \textbf{0.443} & \textbf{85.1} & \textbf{23.00} & \textbf{56.09} & \textbf{40.26} & \textbf{6.72} & \textbf{7.08} \\
\bottomrule
\end{tabularx}
\caption{\textbf{Ablation of the upsampler reconstruction rule.} Metrics follow the frozen-readout evaluation in Table~\ref{tab:dense_comparison}, which also provides the AffineUp row. TRER is calculated from the source metrics using the Bilinear baseline in Table~\ref{tab:dense_comparison}.}
\label{tab:upsampler_ablation}
\end{table*}

\begin{table*}[t]
\centering
\footnotesize
\setlength{\tabcolsep}{4pt}
\renewcommand{\arraystretch}{1.10}
\begin{tabularx}{\textwidth}{@{}Xrrrrrrrrr@{}}
\toprule
Training supervision & \multicolumn{3}{c}{ADE20K} & NYUv2 depth & NYUv2 normals & \multicolumn{3}{c}{SPair-71k} & Overall \\
\cmidrule(lr){2-4}\cmidrule(lr){5-5}\cmidrule(lr){6-6}\cmidrule(lr){7-9}\cmidrule(l){10-10}
 & mIoU $\uparrow$ & Bnd. $\downarrow$ & Small $\downarrow$ & RMSE $\downarrow$ & Mean $\downarrow$ & PCK .10 $\uparrow$ & .05 $\uparrow$ & .01 $\uparrow$ & TRER $\uparrow$ \\
\midrule
Native-grid interpolation & 40.51 & 48.49 & 78.52 & 0.461 & 23.89 & 54.61 & 38.69 & 5.21 & 3.30 \\
Local-crop supervision & 41.21 & 46.48 & \underline{75.81} & 0.4802 & 23.99 & 52.02 & 36.49 & 5.20 & 2.20 \\
Cross-scale & \underline{41.99} & \underline{45.71} & 76.19 & \underline{0.455} & \underline{23.51} & \textbf{56.19} & \textbf{40.52} & \textbf{6.89} & \underline{5.58} \\
\rowcolor{cvprblue!7}
\textbf{Hybrid Supervision} & \textbf{42.84} & \textbf{44.16} & \textbf{75.51} & \textbf{0.443} & \textbf{23.00} & \underline{56.09} & \underline{40.26} & \underline{6.72} & \textbf{7.08} \\
\bottomrule
\end{tabularx}
\caption{\textbf{Effect of training supervision on AffineUp.} We train the same AffineUp architecture using native-grid interpolation, density-matched local-crop features, cross-scale features, or three-source Hybrid Supervision, keeping all other training settings fixed. Evaluation follows the frozen-readout protocol in Table~\ref{tab:dense_comparison}, with the same Bilinear baseline for TRER.}
\label{tab:student_supervision}
\end{table*}

\smallskip\noindent\textbf{Bounded affine combination.}
We combine the two convex aggregations via a bounded affine rule:
\begin{equation}
\hat{\mathbf f}_i=(1+g)\mathbf f_i^+-g\mathbf f_i^-,
\qquad g=\beta_{\max}\sigma(\gamma),
\label{eq:bounded_affine}
\end{equation}
where $\sigma$ is the sigmoid function, $\gamma$ is a learnable scalar shared across locations and images, and $\beta_{\max}=0.5$. The difference $F^+-F^-$ sets the extrapolation direction; $g$ controls its scale and bounds the negative weight mass.

The effective weights $w_{ij}=(1+g)a_{ij}^+-ga_{ij}^-$, collected in $\mathbf w_i=(w_{i1},\ldots,w_{iN})^\top$, satisfy
\begin{equation}
\begin{gathered}
\sum_jw_{ij}=1,\qquad \sum_j\max(-w_{ij},0)\leq g\leq\beta_{\max},\\[-2pt]
\lVert\mathbf w_i\rVert_1\leq1+2g\leq2.
\end{gathered}
\label{eq:affine_bounds}
\end{equation}
The effective weights sum to one and have bounded negative mass, preserving constant signals while allowing reconstruction outside the convex hull. Using unchanged values also preserves the input feature dimension. For fixed weights, source perturbations bounded by $\|\Delta\mathbf p_j\|\leq\epsilon$ produce an aggregated perturbation bounded by $2\epsilon$, by Equation~\ref{eq:affine_bounds}. Thus, the reconstruction can extrapolate without arbitrarily amplifying perturbations of its source values.

Unlike Differential Transformer's difference of attention maps~\cite{differential_transformer}, our effective weights sum to one, have bounded negative mass, and aggregate unchanged frozen values.

\smallskip\noindent\textbf{Learning with Hybrid Supervision.}
We freeze the vision encoder and train AffineUp from scratch without downstream task labels. The student maps $16\times16$ coarse features $P$ and $448\times448$ RGB guidance $I$ to a $64\times64$ output $\hat F$, supervised by $S=S_{\mathrm{hybrid}}(I)$. For feature maps $X,Y$, let $\mathbf x_i,\mathbf y_i\in\mathbb R^C$ denote corresponding feature vectors at $M$ spatial positions. We combine cosine distance with a scaled squared error~\cite{jafar,anyup}:
\begin{equation}
\ell(X,Y)=\frac1M\sum_{i=1}^M\left[1-\cos(\mathbf x_i,\mathbf y_i)+\frac{\|\mathbf x_i-\mathbf y_i\|_2^2}{Cr_i^2}\right],
\label{eq:appendix_feature_loss}
\end{equation}
where $\cos$ denotes cosine similarity and \mbox{$r_i=\max_c y_{ic}-\min_c y_{ic}+10^{-6}$}. The cosine term matches feature direction, while the target's channel range scales the squared-error term. Let $U(I,P;R)$ denote the output on an $R\times R$ grid and $D_{16}$ area downsampling to the input grid. Each loss term averages over its own spatial grid. With $\hat F=U(I,P;64)$, the objective is
\begin{equation}
\begin{aligned}
\mathcal L={}&\ell(\hat F,S)+0.1\ell(D_{16}(\hat F),P)\\
&+0.1\ell\big(U(\widetilde I,P;224),\operatorname{sg}[U(I,P;224)]\big),
\end{aligned}
\label{eq:appendix_training_loss}
\end{equation}
where $\operatorname{sg}$ stops gradients~\cite{simsiam} and $\widetilde I$ changes the RGB appearance while preserving spatial alignment. The two regularizers preserve coarse input features and encourage stable outputs under appearance changes~\cite{temporalensembling,byol}. Appendix~\ref*{sec:implementation_details} gives the augmentation and optimization details.

\section{Experiments}
\label{sec:experiments}

We evaluate AffineUp on dense prediction benchmarks under both frozen and task-trained readouts, followed by zero-shot transfer across vision encoders and output resolutions, as well as computational efficiency.

\subsection{Experimental Setup}
\label{sec:experimental_setup}

We compare AffineUp with bilinear interpolation, FeatUp-JBU~\cite{featup}, JAFAR~\cite{jafar}, LoftUp~\cite{loftup}, AnyUp~\cite{anyup}, NAF~\cite{naf}, and RaysUp~\cite{raysup}. AffineUp is trained with frozen DINOv2-S/14 features. We use the ImageNet~\cite{imagenet_ilsvrc} training images without class labels and train for 100,000 AdamW~\cite{adamw} updates with batch size four and a learning rate of $2\times10^{-4}$. Frozen-readout evaluation uses heads pretrained on native features at $448\times448$; task-trained evaluation fits segmentation probes at $448\times448$ and geometry readouts under Probe3D~\cite{probe3d} at $224\times224$. Segmentation probes use 5 epochs on COCO-Stuff and 20 epochs on PASCAL VOC and ADE20K.

Evaluation covers segmentation on ADE20K~\cite{ade20k}, COCO-Stuff~\cite{cocostuff}, and PASCAL VOC~\cite{voc}; depth and normals on NYUv2~\cite{nyuv2}; and correspondence on SPair-71k~\cite{spair}. ADE20K uses 150 semantic classes with unlabeled pixels ignored. Boundary error is measured in a $5\times5$ neighborhood of label transitions; small-region error uses four-connected same-class components of at most 196 pixels on the 448-pixel grid. We evaluate all 2,000 ADE20K validation images, 654 NYUv2 test images, and 12,234 SPair-71k test pairs. All methods share task-specific evaluation settings; Appendix~\ref*{sec:trer_details} details the splits, readouts, masks, and metric aggregation.

\subsection{Comparison on Dense Vision Tasks}
\label{sec:dense_results}

Tables~\ref{tab:dense_comparison} and~\ref{tab:published_fitted} report frozen-readout and task-trained results, respectively. Frozen readouts test compatibility with existing heads, whereas task-trained readouts test how well a new head can use the refined features. The results under both protocols show that spatial detail can improve while preserving the original feature space. Individual metrics use published baseline values where available. TRER is computed from the source metrics against the Bilinear row in Table~\ref{tab:dense_comparison}, following Section~\ref{sec:trer_selection}.

\begin{figure}[t]
\centering
\includegraphics[width=\linewidth]{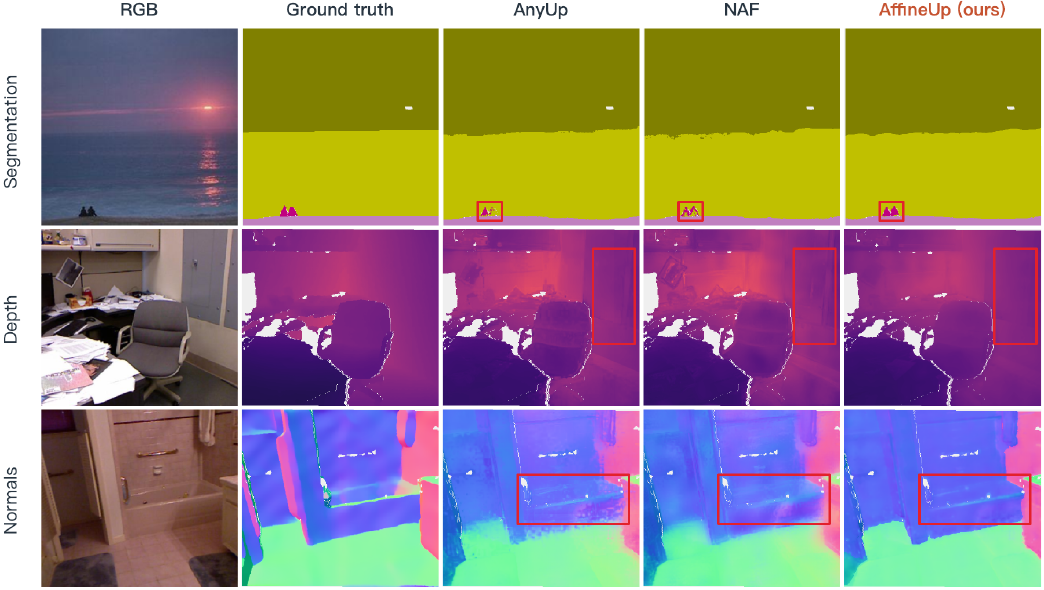}
\caption{\textbf{Qualitative results on dense prediction tasks.} From top to bottom: semantic segmentation, depth estimation, and surface normal estimation. Each row shows the input image, ground truth, and predictions from AnyUp, NAF, and AffineUp.}
\label{fig:dense_prediction_examples}
\end{figure}

\smallskip\noindent\textbf{Frozen-readout performance.}
AffineUp leads on all nine frozen-readout endpoints and reaches a TRER of 7.08 (Table~\ref{tab:dense_comparison}). It improves ADE20K mIoU by 1.24 percentage points over the strongest baseline and raises PCK@0.01 from 4.78\% to 6.72\%, with consistent gains in depth and normals. Figure~\ref{fig:dense_prediction_examples} shows qualitative comparisons.

\smallskip\noindent\textbf{Task-trained performance.}
AffineUp also leads on all eight task-trained endpoints (Table~\ref{tab:published_fitted}). Relative to the strongest baselines, it improves ADE20K mIoU by 2.20 percentage points and reduces absolute depth RMSE from 0.4622\,m to 0.4337\,m, showing that its benefits extend to readouts fitted on the upsampled features.

\subsection{Encoder and Resolution Transfer}
\label{sec:generalization}

\smallskip\noindent\textbf{Encoder transfer.}
We transfer the frozen upsampler to SigLIP~\cite{siglip2} and DeiT~\cite{deit}, with DINOv2 as an in-domain control and task-trained readouts for each encoder (Table~\ref{tab:encoder_transfer}). The DINOv2 control follows Table~\ref{tab:published_fitted}, whereas Table~\ref{tab:dense_comparison} uses frozen readouts. AffineUp leads on all three SigLIP metrics, including a 1.01-point gain in COCO mIoU over the strongest baseline. On DeiT, it achieves the best depth results and the second-best segmentation result, slightly below multi-backbone AnyUp (54.62\% versus 54.83\%).

On ADE20K, we apply the same frozen AffineUp checkpoint to DINOv2-S/14, B/14, and L/14. AffineUp achieves the highest mIoU and lowest small-region error on both larger backbones, with mIoU gains of 2.87 and 3.53 percentage points over Bilinear, respectively (Table~\ref{tab:dinov2_size_transfer}).

\begin{table}[t]
\centering
\footnotesize
\setlength{\tabcolsep}{5pt}
\renewcommand{\arraystretch}{1.10}
\begin{tabularx}{\columnwidth}{@{}l>{\raggedright\arraybackslash}Xrrrr@{}}
\toprule
DINOv2 & Upsampler & mIoU $\uparrow$ & $\Delta$ (pp) & Bnd. $\downarrow$ & Small $\downarrow$ \\
\midrule
S/14 & Bilinear & 39.73 & 0.00 & 50.28$^{\mathrm r}$ & 78.65$^{\mathrm r}$ \\
 & AnyUp & 40.83 & +1.10 & \underline{44.99}$^{\mathrm r}$ & \underline{77.48}$^{\mathrm r}$ \\
 & NAF & \underline{41.60}$^{\mathrm r}$ & \underline{+1.87} & 45.18$^{\mathrm r}$ & 79.47$^{\mathrm r}$ \\
\rowcolor{cvprblue!7}
 & \textbf{AffineUp (ours)} & \textbf{42.84} & \textbf{+3.11} & \textbf{44.16} & \textbf{75.51} \\
\midrule
B/14 & Bilinear$^{\mathrm r}$ & 42.31 & 0.00 & 49.33 & \underline{77.37} \\
 & AnyUp$^{\mathrm r}$ & 43.52 & +1.21 & \underline{44.66} & 77.65 \\
 & NAF$^{\mathrm r}$ & \underline{44.35} & \underline{+2.04} & \textbf{43.78} & 78.68 \\
\rowcolor{cvprblue!7}
 & \textbf{AffineUp (ours)} & \textbf{45.18} & \textbf{+2.87} & 44.91 & \textbf{77.10} \\
\midrule
L/14 & Bilinear$^{\mathrm r}$ & 42.50 & 0.00 & 49.39 & \underline{77.01} \\
 & AnyUp$^{\mathrm r}$ & 43.94 & +1.44 & \underline{44.56} & 77.05 \\
 & NAF$^{\mathrm r}$ & \underline{44.92} & \underline{+2.42} & \textbf{43.80} & 78.67 \\
\rowcolor{cvprblue!7}
 & \textbf{AffineUp (ours)} & \textbf{46.03} & \textbf{+3.53} & 44.93 & \textbf{76.86} \\
\bottomrule
\end{tabularx}
\caption{\textbf{Transfer across DINOv2 backbone sizes.} ADE20K evaluation uses frozen readouts. S/14 results come from Table~\ref{tab:dense_comparison}. B/14 and L/14 use 150-class mIoU. $\Delta$ is the mIoU gain over Bilinear.}
\label{tab:dinov2_size_transfer}
\end{table}

\smallskip\noindent\textbf{Resolution transfer.}
Table~\ref{tab:resolution_transfer} evaluates $16\to112$, $32\to224$, and $32\to112$ feature-grid transfer, with RGB guidance matching the output resolution. AffineUp leads on all endpoints in the first two settings and on both depth metrics at $32\to112$, where its segmentation mIoU is slightly below AnyUp (62.03\% versus 62.07\%).

\subsection{Computational Efficiency}
\label{sec:efficiency}

Table~\ref{tab:efficiency} compares single-call upsampler costs on the same RTX A6000, using batch size 1 and FP32 with TF32 disabled. Measurements exclude the encoder and task readout; Appendix~\ref*{sec:implementation_details} provides the timing, FLOP-counting, and implementation details. Latency is the median CUDA-event time over five measurement rounds. Peak allocated memory includes the model, inputs, and output. FLOPs count two operations per MAC, including attention, resizing, and normalization. AffineUp processes output queries in chunks while keeping all source tokens available to each query.

At $448\times448$, AffineUp takes 122.432\,ms versus AnyUp's 258.883\,ms, with peak memory of 1.010\,GB versus 1.271\,GB. Hybrid Supervision adds no inference cost.

\subsection{Upsampler Ablation}
\label{sec:upsampler_ablation}

Table~\ref{tab:upsampler_ablation} isolates branch capacity from the reconstruction rule. A uses one convex branch; B uses the same dual-branch architecture and gate as AffineUp but combines outputs as $(1-g)F^++gF^-$; C uses $(1+g)F^+-gF^-$. All variants share global token access and Hybrid Supervision, and B and C have matched parameter counts.

{\looseness=-1
Adding a second convex branch improves segmentation but worsens depth and normals. At matched parameter count, bounded affine reconstruction improves all nine endpoints over the dual-branch convex variant and raises TRER from 3.51 to 7.08. Both variants use two attention distributions over the same source tokens; their main difference is whether the final combination permits negative coefficients. The comparison therefore links the improvement to the reconstruction rule. Allowing one learned feature mixture to subtract from another provides a benefit that the additional convex branch alone does not achieve.\par}

\smallskip\noindent\textbf{Effect of supervision.}
{\looseness=-1
With the AffineUp architecture fixed, native-grid, local-crop, cross-scale, and Hybrid Supervision achieve TRER scores of 3.30, 2.20, 5.58, and 7.08, respectively (Table~\ref{tab:student_supervision}). Local crops outperform cross-scale supervision on small-region error but yield lower overall performance. Compared with cross-scale supervision, Hybrid Supervision increases mIoU from 41.99\% to 42.84\% and reduces depth RMSE from 0.455\,m to 0.443\,m, while also improving boundary, small-region, and normal errors. Cross-scale supervision retains a small advantage on all three correspondence metrics. This trade-off supports Hybrid Supervision as a balanced training target across tasks. Together, Tables~\ref{tab:upsampler_ablation} and~\ref{tab:student_supervision} examine the two design choices under controlled conditions: the reconstruction rule with supervision fixed, and training supervision with the upsampler architecture fixed.\par}

\section{Discussion and Limitations}
\label{sec:limitations}

{\looseness=-1
With shared region denominators, Table~\ref*{tab:convex_reachability} reports globally unreachable-error rates of 2.465\% on boundaries and 10.662\% in small regions for AnyUp and JAFAR, versus 0.007450\% and 0.329135\% for bounded affine reconstruction.\par}

Two limitations remain. Outputs are confined to the affine span of the source features, so directions outside that span remain unreachable. Global attention costs scale with the product of source and output token counts~\cite{flashattention}, and Hybrid Supervision requires additional encoder passes during training.

\section{Conclusion}
\label{sec:conclusion}

{\looseness=-1
We presented AffineUp, which combines Hybrid Supervision with bounded affine feature reconstruction. Complementary frozen-encoder features provide dense supervision, while signed aggregation expands reconstruction beyond the source-token convex hull. Experiments show gains across dense prediction tasks, feature encoders, and output resolutions.\par}

\section*{Acknowledgments}
This work was supported by the project ``Research on Multimodal Semantic Alignment Mechanism under Visual Manifold Structural Fidelity Constraints'' (Grant No.\ 62676114).

\FloatBarrier
{\small
\nocite{anyup,hrdv2,jafar,lift,loftup,naf,raysup,wrc}
\bibliographystyle{ieeenat_fullname}
\bibliography{main}
}

\clearpage
\appendix
\setcounter{table}{0}
\setcounter{equation}{0}
\renewcommand{\thetable}{A\arabic{table}}
\renewcommand{\theequation}{A\arabic{equation}}
\twocolumn[{%
  \centering\Large\bfseries Appendix\par\medskip
}]
\section{Evidence for the Two Limitations}
\label{sec:diagnostic_appendix}

\subsection{Crop-Dependent Training Supervision}
\label{sec:crop_diagnostic}
We test whether identical image patches receive consistent target features when encoded within different local crop windows. Our diagnostic evaluates 50 ADE20K validation images with 16 aligned patch queries per image. After resizing the shorter side to 448 pixels and taking a central $448\times448$ view, we extract two overlapping $224\times224$ crops with top-left coordinates $(56,56)$ and $(154,154)$. Because their 98-pixel offset is an exact multiple of the 14-pixel patch stride, paired queries cover the exact same underlying image pixels while differing only in surrounding crop context and relative positional coordinates.

Each crop is encoded independently with a frozen DINOv2-S/14 backbone to obtain normalized 384-dimensional patch features. Let $\mathbf t_{\mathrm A}$ and $\mathbf t_{\mathrm B}$ denote the resulting target features at the same physical image location, and let $\mathbf f$ be any shared prediction that does not depend on the crop identity. Under channel-averaged mean squared error (MSE), the paired reconstruction loss decomposes as:
\begin{equation}
\begin{aligned}
E(\mathbf f)&=\tfrac12\bigl[\operatorname{MSE}(\mathbf f,\mathbf t_{\mathrm A})+\operatorname{MSE}(\mathbf f,\mathbf t_{\mathrm B})\bigr]\\
&=\underbrace{\tfrac14\operatorname{MSE}(\mathbf t_{\mathrm A},\mathbf t_{\mathrm B})}_{V}
+\operatorname{MSE}\!\left(\mathbf f,\tfrac{\mathbf t_{\mathrm A}+\mathbf t_{\mathrm B}}{2}\right).
\end{aligned}
\label{eq:crop_error_floor}
\end{equation}
Here $V$ forms an exact irreducible lower bound for any single-valued prediction $\mathbf f$. To compare $V$ against actual model predictions, we evaluate AnyUp on the full $224\times224$ image ($16\times16$ coarse tokens upsampled to a $32\times32$ grid) and sample its predictions at the aligned query locations to compute the empirical paired error $E$.

\begin{table}[!ht]
\centering
\small
\setlength{\tabcolsep}{3pt}
\renewcommand{\arraystretch}{1.18}
\begin{tabularx}{\columnwidth}{@{}Xr@{}}
\toprule
Quantity & Mean \\
\midrule
Repeated-view MSE & 0.0000 \\
Cross-crop MSE $D$ & 2.1219 \\
Shared-output lower bound $V$ & 0.5305 \\
AnyUp paired MSE $E$ & 2.7458 \\
Floor / paired error $\rho$ (\%) & 19.32 \\
\bottomrule
\end{tabularx}
\caption{\textbf{Crop-dependent references at identical image locations.} Results use 50 images and 800 paired queries. $\rho$ is the ratio of mean $V$ to mean $E$.}
\label{tab:crop_consistency}
\end{table}

As shown in Table~\ref{tab:crop_consistency}, although repeated forward passes on the same view yield zero discrepancy and the overlapping patches share identical pixel content prior to positional encoding, encoding them within different crops produces a large cross-crop MSE ($D = 2.1219$). Consequently, the shift in context and relative position induces an irreducible error floor $V = 0.5305$, which accounts for $19.32\%$ of AnyUp's total paired error $E$.

\subsection{Reconstruction Reachability}
\label{sec:convex_diagnostic}
We evaluate the same 128 ADE20K validation images for all methods, using frozen DINOv2-S/14 features and the official ADE150 linear readout~\cite{dinov2}. Each image is resized along its shorter side and center-cropped to $448\times448$. All diagnostics allow access to all 1,024 source tokens, with infeasibility established by linear-programming certificates~\cite{boyd2004convex}.

Let $\mathcal U_{m,i}$ be the set of method $m$'s erroneous pixels in image $i$ for which no admissible source-token combination yields the correct class. For a family of pixel sets $\mathcal G=(\mathcal G_i)_i$ shared by all methods, we report
\begin{equation}
R_m(\mathcal G)=100\,\frac{\sum_i|\mathcal U_{m,i}\cap\mathcal G_i|}{\sum_i|\mathcal G_i|}.
\label{eq:regional_unreachability}
\end{equation}
AnyUp and JAFAR use nonnegative, unit-sum coefficients~\cite{anyup,jafar}. AffineUp uses unit-sum coefficients with negative mass bounded by the checkpoint's gate $g\approx0.5$. FeatUp-JBU~\cite{featup} retains its frozen final channel transformation and observed effective gain and negative-mass budgets, relaxed to groupwise bounds. Its rates are certified lower bounds; the 140 numerically unresolved pixels lie outside both the boundary and small-region masks.

\noindent\begin{minipage}[t]{\columnwidth}
\captionsetup{type=table}
\centering
\footnotesize
\setlength{\tabcolsep}{3pt}
\renewcommand{\arraystretch}{1.18}
\begin{tabularx}{\columnwidth}{@{}Xrrr@{}}
\toprule
 & \multicolumn{3}{c}{Unreachable errors (\% of region pixels) $\downarrow$} \\
\cmidrule(l){2-4}
Method & All valid & Boundary & Small region \\
\midrule
\textit{Shared pixels} & \textit{23,792,956} & \textit{2,281,845} & \textit{59,550} \\
AnyUp & 1.077823 & 2.465110 & 10.661629 \\
JAFAR & 1.077823 & 2.465110 & 10.661629 \\
FeatUp-JBU & $\geq0.413996$ & $\geq0.950547$ & $\geq5.554996$ \\
\rowcolor{cvprblue!7}
\textbf{AffineUp} & \textbf{0.000824} & \textbf{0.007450} & \textbf{0.329135} \\
\bottomrule
\end{tabularx}
\caption{\textbf{Globally unreachable errors with shared denominators.} Each column uses the same valid-pixel mask for every method on 128 ADE20K images. Reconstruction constraints are described above; FeatUp-JBU rates are certified lower bounds.}
\label{tab:convex_reachability}
\end{minipage}

\twocolumn[{%
\begin{minipage}[t]{\textwidth}
We pool pixel counts across images. The three masks cover all valid pixels, a boundary band, and small regions. Boundaries are formed by marking both sides of horizontal and vertical transitions between valid labels, dilating with a $5\times5$ neighborhood, and intersecting with the valid-pixel mask. Small regions are four-connected same-label components with at most 196 pixels. Unlabeled pixels are excluded. Boundary and small-region masks can overlap.

AnyUp and JAFAR share identical convex-unreachable sets (Table~\ref{tab:convex_reachability}). Their small-region rate is 9.89 times the full-image rate. Bounded affine reconstruction reduces the small-region count from 6,349 to 196 (96.91\%) and the boundary count from 56,250 to 170. Figure~\ref{fig:reachability_spatial} maps these spatial patterns, including the single small component containing all 196 remaining affine-unreachable pixels.
\end{minipage}
\par\medskip
\section{Training Supervision: Full Results}
\label{sec:supervision_full}

\noindent\begin{minipage}{\textwidth}
\captionsetup{type=table}
\centering
\footnotesize
\setlength{\tabcolsep}{3pt}
\renewcommand{\arraystretch}{1.22}
\begin{tabularx}{\textwidth}{@{}Xrrrrrrrrr@{}}
\toprule
Supervision & \multicolumn{3}{c}{Segmentation} & Depth & Normals & \multicolumn{3}{c}{Correspondence} & Overall \\
\cmidrule(lr){2-4}\cmidrule(lr){5-5}\cmidrule(lr){6-6}\cmidrule(lr){7-9}\cmidrule(l){10-10}
 & mIoU $\uparrow$ & Bnd. $\downarrow$ & Small $\downarrow$ & RMSE $\downarrow$ & Mean $\downarrow$ & PCK .10 $\uparrow$ & .05 $\uparrow$ & .01 $\uparrow$ & \textbf{TRER} $\uparrow$ \\
\midrule
Bilinear & 44.02 & 50.15 & 81.73 & \underline{0.56054} & 24.223 & 54.46 & 38.40 & 5.09 & 0.000 \\
Local crops$^{\dagger}$ (\hyperlink{cite.anyup}{AnyUp}, \hyperlink{cite.wrc}{WRC}, \hyperlink{cite.raysup}{RaysUp}) & 41.17 & 47.15 & \textbf{73.72} & 0.68035 & 25.099 & 49.15 & 36.50 & 7.00 & -6.416 \\
Cross-scale$^{\dagger}$ (\hyperlink{cite.lift}{LiFT}, \hyperlink{cite.jafar}{JAFAR}, \hyperlink{cite.naf}{NAF}) & 43.91 & 46.53 & \underline{75.81} & 0.58293 & \underline{23.832} & \underline{54.98} & \underline{41.12} & \underline{7.75} & \underline{1.292} \\
Mask refinement$^{\dagger\ddagger}$ (\hyperlink{cite.loftup}{LoftUp}) & \textbf{45.59} & \textbf{46.19} & 81.86 & 0.57575 & 25.372 & 33.80 & 19.91 & 2.20 & -7.521 \\
Shift fusion$^{\dagger}$ (\hyperlink{cite.hrdv2}{HR-Dv2}) & 43.73 & 50.65 & 79.03 & 0.58167 & 24.681 & 54.15 & 37.42 & 4.29 & -1.524 \\
\rowcolor{cvprblue!7}
\textbf{Hybrid Supervision (ours)} & \underline{45.38} & \underline{46.20} & 76.93 & \textbf{0.55489} & \textbf{23.138} & \textbf{56.94} & \textbf{42.84} & \textbf{8.21} & \textbf{4.049} \\
\bottomrule
\end{tabularx}
\caption{\textbf{Comparison of training supervision across dense vision tasks.} All supervision features are aligned to a $64\times64$ grid. ADE20K uses full images resized to $448\times448$, with features bilinearly resized to this resolution before the frozen readout. NYUv2 readouts are trained separately for each supervision construction. TRER uses the Bilinear baseline in this table. Linked papers identify representative uses of each mechanism; $\dagger$ denotes controlled adaptations, with RaysUp referring to its crop variant and LoftUp to stage 1. $\ddagger$ indicates pretrained SAM mask priors. Segmentation and PCK values are percentages, depth RMSE is in metres, and normal error is in degrees. Bold and underline indicate the best and second-best values, with ties sharing the same rank.}
\label{tab:reference}
\end{minipage}
\par\medskip\noindent\begin{minipage}{\textwidth}
\captionsetup{type=table}
\centering
\footnotesize
\setlength{\tabcolsep}{3pt}
\renewcommand{\arraystretch}{1.15}
\begin{tabularx}{\textwidth}{@{}Xcrrrrrrrrr@{}}
\toprule
Supervision & Weights & \multicolumn{3}{c}{Segmentation} & Depth & Normals & \multicolumn{3}{c}{Correspondence} & Overall \\
\cmidrule(lr){3-5}\cmidrule(lr){6-6}\cmidrule(lr){7-7}\cmidrule(lr){8-10}\cmidrule(l){11-11}
 & $(\alpha_{\mathrm n},\alpha_{\mathrm q},\alpha_{\mathrm s},\alpha_{\mathrm c})$ & mIoU $\uparrow$ & Bnd. $\downarrow$ & Small $\downarrow$ & RMSE $\downarrow$ & Mean $\downarrow$ & PCK .10 $\uparrow$ & .05 $\uparrow$ & .01 $\uparrow$ & TRER $\uparrow$ \\
\midrule
Native only & $(1,0,0,0)$ & 44.02 & 50.15 & 81.73 & 0.56054 & 24.223 & 54.46 & 38.40 & 5.09 & 0.000 \\
Query only & $(0,1,0,0)$ & 44.28 & 49.45 & 76.68 & 0.58103 & 24.481 & 55.41 & 39.67 & 5.74 & -0.108 \\
Cross-scale only & $(0,0,1,0)$ & 43.91 & 46.53 & \underline{75.81} & 0.58293 & 23.832 & 54.98 & 41.12 & 7.75 & 1.292 \\
Native + scale & $(\frac12,0,\frac12,0)$ & 45.09 & 47.42 & 78.91 & 0.55532 & 23.536 & 55.65 & 41.00 & 7.20 & 2.596 \\
Query + scale & $(0,\frac12,\frac12,0)$ & 45.25 & 47.19 & 76.21 & 0.56678 & 23.717 & 56.08 & 41.61 & 7.39 & 2.414 \\
Uniform Native + Query + Scale & $(\frac13,\frac13,\frac13,0)$ & 45.36 & 47.69 & 78.24 & 0.55761 & 23.666 & 56.16 & 41.31 & 7.08 & 2.550 \\
Native + query + scale & $(\frac14,\frac14,\frac12,0)$ & 45.31 & 47.14 & 77.64 & 0.55922 & 23.568 & 56.00 & 41.58 & 7.48 & 2.766 \\
Native + Query + Scale + Crop & $(\frac15,\frac15,\frac25,\frac15)$ & \underline{45.65} & 46.46 & 76.90 & \underline{0.55213} & \underline{23.209} & \underline{57.21} & 42.80 & 7.99 & \textbf{4.122} \\
Uniform four-source fusion & $(\frac14,\frac14,\frac14,\frac14)$ & \textbf{45.72} & 46.69 & 77.20 & \textbf{0.55160} & 23.225 & \textbf{57.28} & \underline{42.84} & 7.86 & \underline{4.078} \\
Query + Scale + Crop & $(0,\frac14,\frac12,\frac14)$ & 45.49 & \textbf{46.09} & \textbf{75.49} & 0.56052 & 23.227 & 57.00 & \textbf{42.93} & \textbf{8.24} & 3.912 \\
Native + Query + Crop & $(\frac13,\frac13,0,\frac13)$ & 45.45 & 47.31 & 77.67 & 0.55784 & 23.426 & 56.66 & 42.11 & 7.33 & 3.142 \\
\rowcolor{cvprblue!7}
\textbf{Hybrid: Native + Scale + Crop} & $(\frac14,0,\frac12,\frac14)$ & 45.38 & \underline{46.20} & 76.93 & 0.55489 & \textbf{23.138} & 56.94 & \underline{42.84} & \underline{8.21} & 4.049 \\
\bottomrule
\end{tabularx}
\caption{\textbf{Components and fusion weights of training supervision.} Weights follow Native, Query, Cross-scale, and Crop order. All eight task metrics and TRER use the same definitions, units, and full-benchmark evaluation as Table~\ref{tab:reference}. Bold and underline mark the best and second-best displayed values per metric, respectively; ties share the same rank.}
\label{tab:ablation}
\end{minipage}

\par\medskip
}]

\setcounter{figure}{0}
\renewcommand{\thefigure}{A\arabic{figure}}
\begin{figure*}[!t]
\begin{minipage}{\textwidth}
\section*{Additional Qualitative Results}
\end{minipage}
\centering
\includegraphics[width=\textwidth]{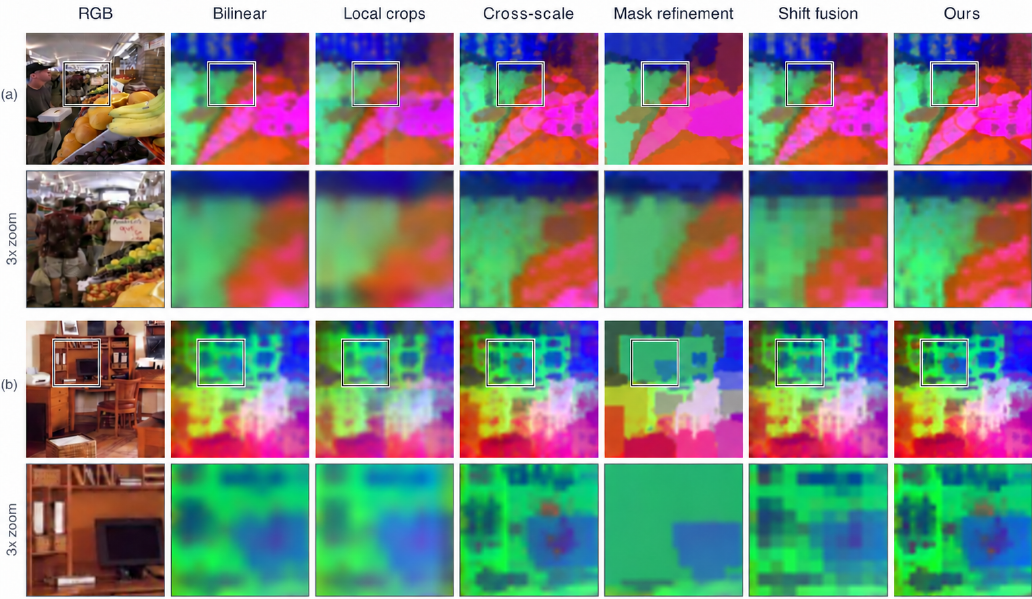}
\caption{\textbf{Full comparison of training supervision.} Two scenes compare the six supervision constructions. The row below each full view shows the boxed regions at approximately $3\times$ magnification.}
\label{fig:supervision_full}
\end{figure*}

\begin{figure*}[!t]
\centering
\includegraphics[width=0.86\textwidth]{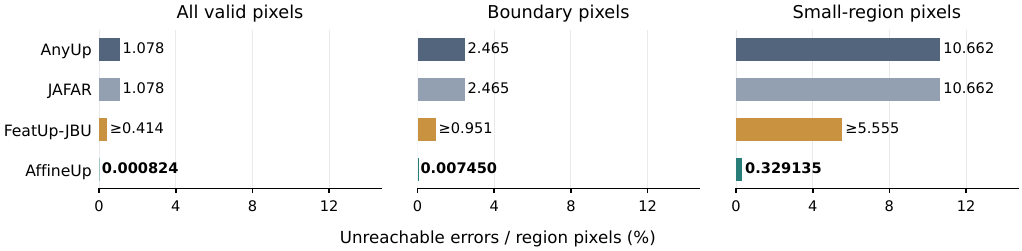}\\[4pt]
\includegraphics[width=0.86\textwidth]{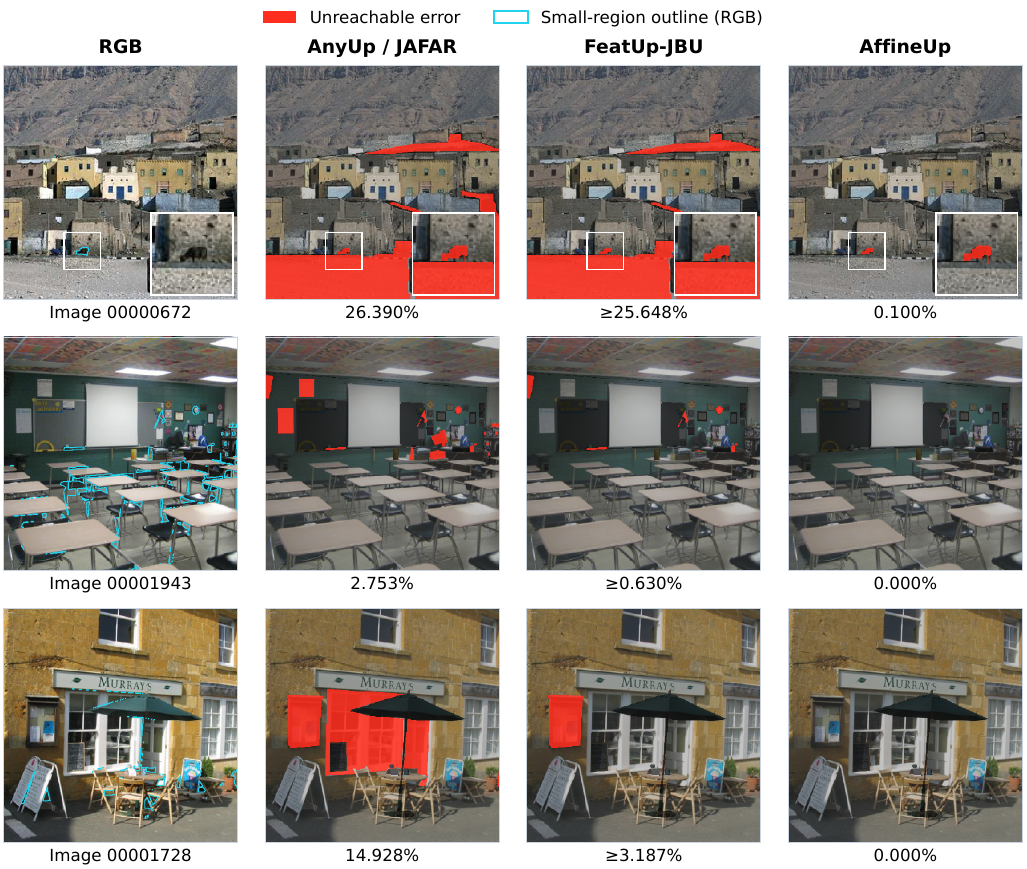}
\caption{\textbf{Spatial distribution of globally unreachable errors.} Top: regional rates from Table~\ref{tab:convex_reachability}, with identical denominators across methods. Bottom: red marks certified unreachable errors; cyan outlines small regions in the RGB views. AnyUp and JAFAR share the same masks. From top to bottom, the examples have the largest convex-unreachable pixel counts over the full image, small regions, and boundaries, respectively. Labels below the method views use each image's full valid-pixel count as the shared denominator. Insets show the same $70\times70$ crop containing the remaining affine-unreachable component. FeatUp-JBU rates are lower bounds. These maps depict reconstruction reachability, not learned error correction.}
\label{fig:reachability_spatial}
\end{figure*}

\begin{figure*}[!t]
\begin{minipage}{\textwidth}
\section*{Downstream Task Comparisons}
\end{minipage}
\centering
\includegraphics[width=0.96\textwidth]{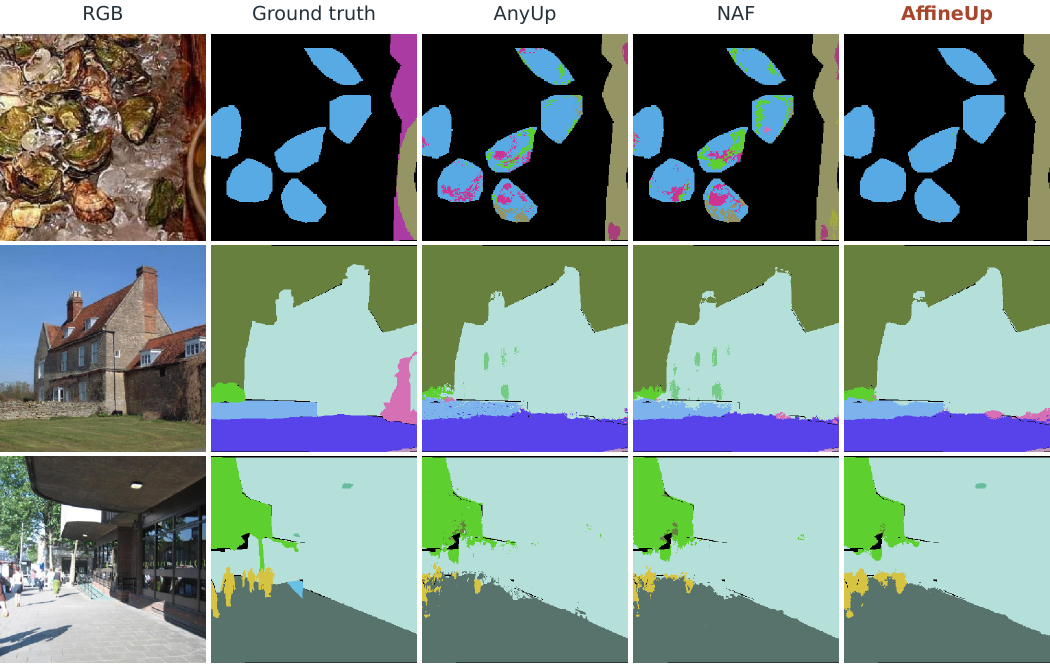}
\caption{\textbf{Semantic segmentation on ADE20K.} Selected validation examples compare AnyUp, NAF, and AffineUp with a shared frozen readout. Colors denote semantic classes and black indicates ignored pixels.}
\label{fig:appendix_seg_examples}
\end{figure*}

\begin{figure*}[!t]
\centering
\includegraphics[width=0.96\textwidth]{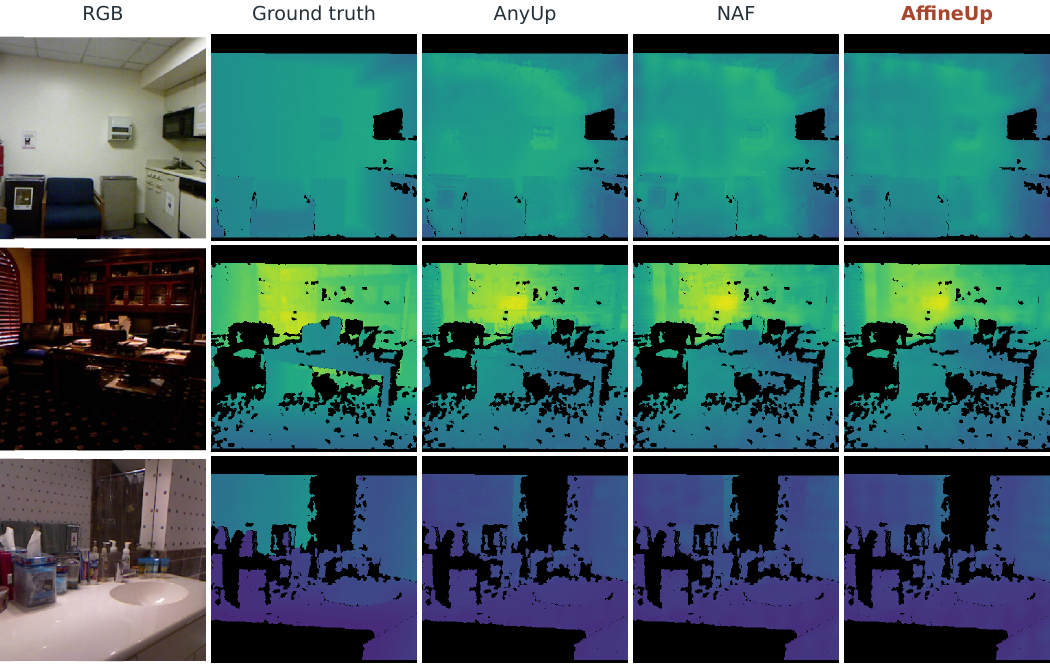}
\caption{\textbf{Monocular depth estimation on NYUv2.} Selected test examples use a shared frozen depth readout. All ground-truth and predicted depth maps use the same color scale, spanning 0--6\,m. Black denotes pixels with invalid ground-truth depth.}
\label{fig:appendix_depth_examples}
\end{figure*}

\begin{figure*}[!t]
\centering
\includegraphics[width=0.96\textwidth]{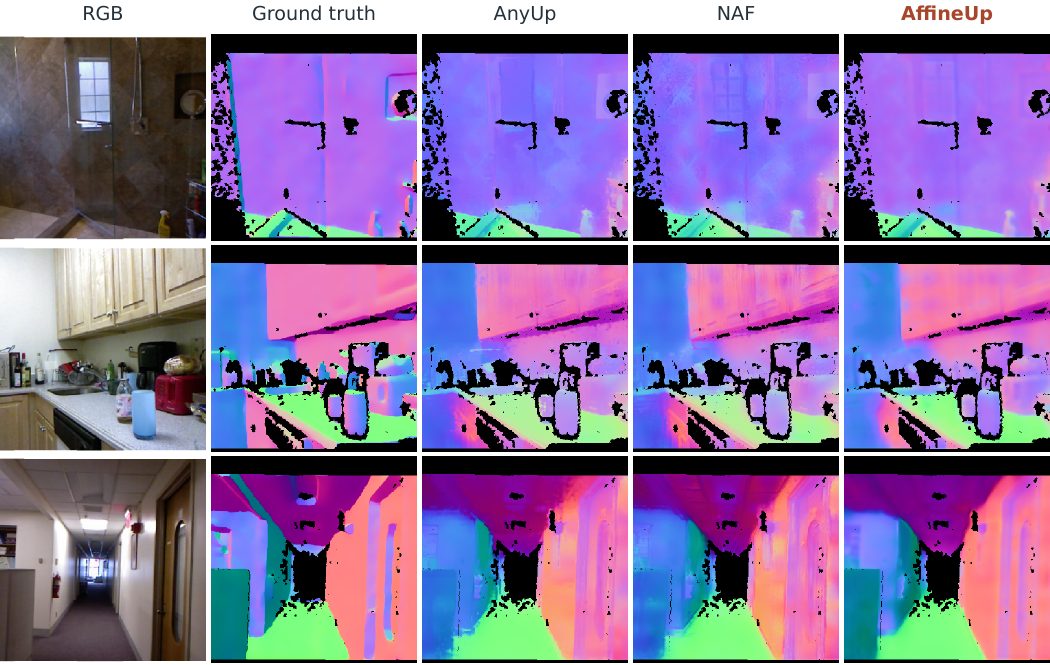}
\caption{\textbf{Surface normal estimation on NYUv2.} Selected test examples use the same frozen normal readout. RGB encodes the $x$, $y$, and $z$ components of the unit normals. Black marks pixels outside the common validity mask.}
\label{fig:appendix_normal_examples}
\end{figure*}

\begin{figure*}[!t]
\centering
\includegraphics[width=0.90\textwidth]{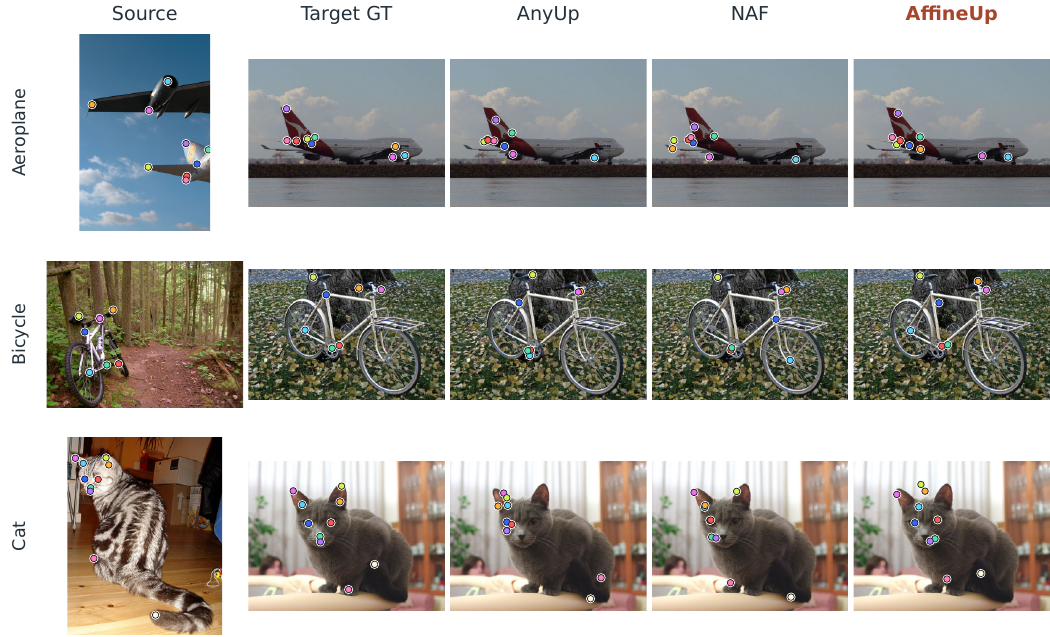}
\caption{\textbf{Semantic correspondence on SPair-71k.} Each row shows a source image, annotated target keypoints, and predictions from AnyUp, NAF, and AffineUp on full images. Matching colors identify corresponding keypoints across columns.}
\label{fig:appendix_spair_examples}
\end{figure*}

\section{Implementation Details}
\label{sec:implementation_details}

\smallskip\noindent\textbf{Training images and features.}
We train on the 1,281,167 ImageNet training images~\cite{imagenet_ilsvrc} without using their class labels. We resize each image's shorter side to 448 pixels and take a central $448\times448$ crop. RGB values are scaled to $[0,1]$ and normalized with ImageNet mean $(0.485,0.456,0.406)$ and standard deviation $(0.229,0.224,0.225)$. The frozen DINOv2-S/14 encoder supplies 384-dimensional patch features after its final layer normalization. For the student input, we downsample the guidance image $I$ to a $224\times224$ view $I_{\mathrm L}$ using antialiased bilinear interpolation and extract a $16\times16$ feature map $P$. The student receives this map and the 448-pixel RGB guide, and predicts $64\times64$ features. Hybrid Supervision is constructed from the same 448-pixel view using the procedure in Appendix~\ref{sec:reference_details}.

\smallskip\noindent\textbf{Upsampler.}
We retain AnyUp's RGB-guided query and key encoders~\cite{anyup}. Cross-attention uses 128-dimensional queries and keys split into four heads. Both query branches attend to every source token. We average attention weights across heads before multiplying by the original source values. The second branch adds a bias-free $128\times128$ matrix, initialized orthogonally, and one scalar gate parameter initialized to zero. Hence, $g=0.5\sigma(0)=0.25$ at initialization. These additions contain 16,385 parameters. The output keeps the input feature dimension because the value vectors are used directly. Query chunks of 1,024 positions reduce memory use while retaining all source keys for each query.

With $N$ source tokens and $M=H_{\mathrm{out}}W_{\mathrm{out}}$ output locations, the head-averaged matrices $\mathbf A^\pm\in\mathbb R^{M\times N}$ multiply $\mathbf P\in\mathbb R^{N\times C}$, the flattened source map $P$ with rows $\mathbf p_j^\top$:
\begin{equation}
\begin{aligned}
F^{\pm}&=\operatorname{reshape}(\mathbf A^{\pm}\mathbf P),\\
\mathbf f_i^{\pm}&=\sum_j a_{ij}^{\pm}\mathbf p_j,
\end{aligned}
\label{eq:dual_aggregation}
\end{equation}
The reshape operation restores the $H_{\mathrm{out}}\times W_{\mathrm{out}}\times C$ grid. The second query projection is applied before head splitting, and both branches share the feature encoders, keys, and values.

\smallskip\noindent\textbf{Feature loss.}
The feature and training losses are defined in Equations~\ref*{eq:appendix_feature_loss} and~\ref*{eq:appendix_training_loss}. Here, $\operatorname{sg}$ stops gradients. The second term preserves the coarse input features. The last term encourages the same output under appearance changes to the RGB guide~\cite{anyup}. We use AnyUp's strength-1 appearance transform~\cite{anyup}: color changes, grayscale, blur, JPEG compression, contrast and sharpness changes, and noise. These transforms preserve spatial alignment and use the same coarse features $P$.

\smallskip\noindent\textbf{Optimization.}
All upsampler parameters are trained; the vision encoder and reference construction are frozen. We train for a total of 100,000 AdamW~\cite{adamw} updates with batch size four, matching the training budget of AnyUp~\cite{anyup}. The learning rate is $2\times10^{-4}$, with $(\beta_1,\beta_2)=(0.9,0.999)$, weight decay $10^{-5}$, and $\epsilon=10^{-8}$. We accumulate gradients over microbatches of two and use activation checkpointing. Student forward passes use BF16; the feature losses and final affine combination use FP32.

\smallskip\noindent\textbf{Inference.}
The student takes RGB guidance, coarse features, and the requested output grid; reference generation is confined to training. The same weights support different feature dimensions and grid sizes. Table~\ref*{tab:efficiency} measures a single FP32 student call on an RTX A6000.

\smallskip\noindent\textbf{Efficiency measurement.}
We measure one upsampler call, excluding the encoder, readout, multi-view inference, and task-specific postprocessing. Latency is the median CUDA-event time across five measurement rounds. Peak allocated GPU memory is reported in decimal GB and includes the model, inputs, and output. FLOPs count two operations per MAC and include attention, resizing, and normalization. At $112\times112$, NAF pads its attention tensors to $126\times126$ and crops the output while retaining dilation 14; these adaptation costs are included. The measured AffineUp implementation uses cached projections, combined signed attention, and preallocated output buffers with query chunks of 4096. Full task-pipeline costs additionally depend on feature extraction, multi-view inference, and postprocessing.

\section{Construction of Supervision References}
\label{sec:reference_details}

\smallskip\noindent\textbf{Shared coordinates.}
Each construction starts from the same $448\times448$ RGB view and returns a $64\times64\times384$ map. We use frozen DINOv2-S/14 in evaluation mode and retain its final normalized patch tokens. Feature resizing uses bilinear interpolation with \texttt{align\_corners=False}, except where specified below. 

\smallskip\noindent\textbf{Native and cross-scale features.}
Native features come from one 448-pixel encoder pass, followed by $32\to64$ feature interpolation. Cross-scale features come from bilinearly enlarging the RGB image to $896\times896$ before normalization and encoding. This produces a $64\times64$ patch grid directly. These two paths use the same encoder weights at different image sampling scales.

Let $\operatorname{Norm}$ denote input normalization, $E_{\mathrm p}$ the frozen encoder's final-layer-normalized patch features excluding the CLS token, and $\mathcal B$ bilinear resizing. The native and cross-scale references are
\begin{equation}
F_{\mathrm{native}}=\mathcal B_{32\to64}\big(E_{\mathrm{p}}(\operatorname{Norm}(I))\big).
\label{eq:native}
\end{equation}
\begin{equation}
F_{\mathrm{scale}}=E_{\mathrm{p}}\big(\operatorname{Norm}(\mathcal B_{448\to896}(I))\big).
\label{eq:high}
\end{equation}
Native interpolation adds no encoder observations; cross-scale encoding recomputes contextual interactions on the denser token grid.

\smallskip\noindent\textbf{Local crops.}
We split the $448\times448$ image into four non-overlapping $224\times224$ quadrants and resize each to $448\times448$ with bilinear interpolation (\texttt{align\_corners=False}, \texttt{antialias=False}). The frozen encoder produces a $32\times32$ feature map for each crop. We stitch these maps at their original image locations to form a $64\times64$ reference, without feature interpolation. Patch centers are spaced seven pixels apart in original-image coordinates, matching cross-scale encoding. Each crop is encoded with its own context and positional embeddings.

For NYUv2, each supervision construction has its own depth and normal readouts, trained and evaluated on features from that construction with the same capacity and training budget. The readouts are biased $1\times1$ linear layers mapping 384 channels to log depth or a three-component unit normal. We select the learning rate from $\{10^{-4},3\times10^{-4},10^{-3}\}$ on an 81-image subset of the training split, fitting on the other 714 images. Final heads are trained on all 795 training images for 50 epochs with batch size 4 and AdamW. We evaluate the final-epoch heads on all 654 test images and average results over three seeds.

\smallskip\noindent\textbf{Mask refinement.}
Following the mask-based construction of LoftUp~\cite{loftup}, we first resize native features to $448\times448$ using bicubic interpolation. SAM ViT-H~\cite{sam} generates class-agnostic masks from the same RGB view. Its automatic mask generator uses 32 points per side, predicted-IoU threshold 0.88, stability threshold 0.95, and no additional crop layers. For each mask pixel set $\mathcal M$, we compute the current mean $\boldsymbol\mu_{\mathcal M}=|\mathcal M|^{-1}\sum_{j\in\mathcal M}\mathbf f_j$ and update its features as
\begin{equation}
\mathbf f_i\leftarrow0.2\mathbf f_i+0.8\boldsymbol\mu_{\mathcal M},\qquad i\in\mathcal M.
\end{equation}
Masks are applied in the generator's returned order, so overlapping regions receive successive updates. Pixels outside all masks keep their interpolated features. We then resize the result to $64\times64$.

\smallskip\noindent\textbf{Shift fusion.}
Following the aligned-view principle of HR-Dv2~\cite{hrdv2}, we use the original view and eight directions at each of two offsets, one and two pixels, giving 17 views. Shifts are circular image translations. Each view is encoded independently; its feature map is expanded to $448\times448$ with nearest-neighbor sampling and shifted back by the opposite offset. We average the aligned maps equally and resize to $64\times64$.

\smallskip\noindent\textbf{Optional read-only dense-query reference.}
We evaluate this construction as an additional fusion component in Table~\ref{tab:ablation}. Visual Query Tuning~\cite{vqt} learns queries that summarize frozen intermediate ViT features; ViT-Up~\cite{vitup} uses patch-initialized coordinate queries in a trainable hierarchical decoder. Here, both query initialization and feature extraction use the frozen encoder.
A standard full-image encoder pass caches the keys and values at all 12 transformer layers, including the CLS token. We place 4,096 query centers on the $64\times64$ grid, at coordinates $(i+\tfrac12)448/64$, $i=0,\ldots,63$, along each axis. Around each center, a $14\times14$ RGB window is sampled with bilinear interpolation and reflection padding. The frozen patch embedding maps each window to a 384-dimensional query. We add the native positional embeddings interpolated to the query grid.

At each layer, queries use the frozen query projection to attend to that layer's cached keys and values. The attention output projection, residual paths, layer scales, and MLP are the encoder's original frozen operations. Queries do not add keys or values to the cache. Final layer normalization gives the dense reference. All queries therefore read the same full-image context while their initial windows provide spatial detail.

\smallskip\noindent\textbf{Hybrid target.}
For aligned source maps indexed by $\mathcal K=\{\mathrm n,\mathrm q,\mathrm s,\mathrm c\}$, candidate mixtures take the form
\begin{equation}
\begin{aligned}
S_{\boldsymbol\alpha}(I)&=\sum_{k\in\mathcal K}\alpha_kF_k(I),\\
\sum_{k\in\mathcal K}\alpha_k&=1,\qquad\alpha_k\geq0,\quad k\in\mathcal K,
\end{aligned}
\label{eq:fusion}
\end{equation}
where n, q, s, and c denote native-grid, dense-query, cross-scale, and local-crop features. Weights are shared across images. The fixed quadrants make the crop reference deterministic for a given input image.
The selected three-source Hybrid sets $\boldsymbol\alpha=(\tfrac14,0,\tfrac12,\tfrac14)$, omitting dense-query features. The crop map is formed by stitching the four encoded quadrants described above. Fusion directly averages the final-layer-normalized features, without additional normalization, norm matching, or a learned fusion network.

\smallskip\noindent\textbf{Fusion comparisons.}
We construct an independent multi-task development set by randomly sampling from the training splits of ADE20K, NYUv2, and SPair-71k. It contains 200 ADE20K images, 81 NYUv2 images, and 648 SPair-71k pairs, with 36 pairs per category. We compare candidate fusion weights on this set using TRER and its eight component metrics. NYUv2 readouts used for development are fitted on the remaining 714 training images for 50 epochs with batch size 4 and three seeds; learning rates are selected on the 81-image development subset. The selected weights for Native, Scale, and Crop are $(\tfrac14,\tfrac12,\tfrac14)$ and are fixed before final benchmark evaluation. For that evaluation, the final NYUv2 heads are trained on all 795 training images. Table~\ref{tab:ablation} reports full-benchmark results for the fixed mixture, component ablations, and alternative weights.

\section{TRER Calculation}
\label{sec:trer_details}

\smallskip\noindent\textbf{Converting scores to errors.}
TRER measures relative progress from a fixed bilinear baseline. For endpoint $k$ with percentage mIoU or PCK score $s_k$, we use the error $e_k=100-s_k$. For boundary error, small-region error, depth RMSE, and normal angular error, we use the reported error directly. Its relative error reduction against baseline error $e_k^{\mathrm{base}}$ is
\begin{equation}
r_k=100\left(1-\frac{e_k}{e_k^{\mathrm{base}}}\right).
\end{equation}
Thus, $r_k=10$ means a 10\% reduction in error from the baseline. For example, increasing mIoU from 40 to 46 reduces the gap from 60 to 54 and gives $r_k=10$. Reducing depth RMSE from 0.50 to 0.45 gives the same relative reduction.

\smallskip\noindent\textbf{Equal task weights.}
We average endpoints within each task, then average the four task scores:
\begin{equation}
\begin{aligned}
R_{\mathrm{seg}}&=(r_{\mathrm{mIoU}}+r_{\mathrm{Bnd}}+r_{\mathrm{Small}})/3,\\
R_{\mathrm{depth}}&=r_{\mathrm{RMSE}},\qquad R_{\mathrm{normal}}=r_{\mathrm{Mean}},\\
R_{\mathrm{corr}}&=(r_{\mathrm{PCK.10}}+r_{\mathrm{PCK.05}}+r_{\mathrm{PCK.01}})/3,\\
\operatorname{TRER}&=(R_{\mathrm{seg}}+R_{\mathrm{depth}}+R_{\mathrm{normal}}+R_{\mathrm{corr}})/4.
\end{aligned}
\end{equation}
Each task contributes one quarter of the total score. Each segmentation or correspondence endpoint therefore has weight $1/12$, while depth and normals each have weight $1/4$.  The baseline scores zero; positive values indicate average relative error reduction. Scores are not clipped, so increased error contributes a negative term.

\smallskip\noindent\textbf{Endpoint aggregation.}
We compute dataset-level metrics before forming error ratios. For the main frozen-readout benchmark and the supervision comparisons, ADE20K mIoU is computed over 150 semantic classes from the accumulated confusion matrix on all 2,000 validation images, excluding unlabeled pixels. Boundary and small-region errors are the fractions of incorrectly classified valid pixels in their respective masks. The boundary mask expands adjacent-label transitions with a $5\times5$ neighborhood; small regions are four-connected same-class components of at most 196 pixels on the 448-pixel evaluation grid. Depth and normals are evaluated on all 654 NYUv2 test images, with depth restricted to $(0,10]\,\mathrm{m}$. The main frozen-readout benchmark uses heads pretrained on native features~\cite{anyup}. For supervision-reference comparisons, we train depth and normal heads on each reference using the same training protocol and average results over three seeds. For surface normals in the frozen-readout benchmark, we evaluate three frozen linear readouts pretrained on native DINOv2 features; all upsamplers share the same readouts, central crop, and valid-depth mask, averaging per-pixel angular errors within each image and across images and seeds. Correspondence uses all 12,234 SPair-71k test pairs. We resize full images to $448\times448$, bilinearly sample source features at annotated keypoints, and retrieve cosine nearest neighbors in the dense target feature map. PCK thresholds of 0.10, 0.05, and 0.01 are normalized by the maximum side length of the original target bounding box~\cite{sd_dino}, without cropping the input. Keypoint recall is averaged within each class and then across all 18 classes.

\smallskip\noindent\textbf{Transfer protocols.}
The COCO and NYUv2 transfer evaluations in Tables~\ref*{tab:encoder_transfer} and~\ref*{tab:resolution_transfer} follow AnyUp's benchmark~\cite{anyup} with task-trained readouts. Table~\ref*{tab:dinov2_size_transfer} reports frozen ADE20K readout results with 150-class mIoU for DINOv2-B/14 and L/14. AnyUp's single-backbone and multi-backbone checkpoints are evaluated under the same setup. In resolution transfer, RGB guidance matches the requested output grid, and FeatUp-JBU retains its prescribed output-resizing adapter.

\smallskip\noindent\textbf{Score calculation.}
For Tables~\ref*{tab:dense_comparison}, \ref*{tab:upsampler_ablation}, and~\ref*{tab:student_supervision}, TRER uses the eight reported endpoints and the Bilinear baseline in Table~\ref*{tab:dense_comparison}, retaining published values where available. Calculations retain the full available precision of the source metrics and intermediate scores; rounding is applied only for display. $\delta_1$ is excluded. Reference comparisons use their original unrounded metrics and their own bilinear baseline. Radar normalization affects only visualization.

\FloatBarrier

\end{document}